\documentclass[12pt]{article}
\usepackage[margin=1in]{geometry}
\usepackage{setspace}
\usepackage[T1]{fontenc}
\usepackage[utf8]{inputenc}
\usepackage{lmodern}
\usepackage{amsthm,amsmath,amsfonts,amssymb,mathtools}
\usepackage[authoryear,round]{natbib}
\usepackage{graphicx,booktabs,longtable,array,tabularx}
\usepackage{algorithm}
\usepackage[noend]{algpseudocode}
\usepackage{caption}
\usepackage{float}
\usepackage[hidelinks]{hyperref}
\usepackage{bookmark}

\theoremstyle{definition}
\newtheorem{definition}{Definition}
\newtheorem{assumption}{Assumption}
\newtheorem{remark}{Remark}
\theoremstyle{plain}
\newtheorem{proposition}{Proposition}
\newtheorem{theorem}{Theorem}
\DeclareMathOperator*{\argmin}{arg\,min}
\DeclareMathOperator*{\argmax}{arg\,max}
\DeclareMathOperator{\Bern}{Bernoulli}
\newcommand{\E}{\mathbb E}
\newcommand{\Prob}{\mathbb P}
\newcommand{\ind}{\mathbb I}

\newcommand{\cS}{\mathcal S}
\newcommand{\cD}{\mathcal D}
\newcommand{\pang}[1]{#1}
\newenvironment{longlist}{\begin{list}{}{\setlength{\leftmargin}{1.6em}\setlength{\labelwidth}{1.2em}%
  \setlength{\labelsep}{0.4em}}}{\end{list}}

\hypersetup{pdftitle={Bayesian Active Ranking from Pairwise Comparisons: A Unified Framework for LLM Leaderboards},pdfauthor={Muting He, Pangpang Liu, and Will Wei Sun}}

\title{Bayesian Active Ranking from Pairwise Comparisons:\\ A Unified Framework for LLM Leaderboards}
\author{
  Muting He\thanks{School of Management, Fudan University. Email: \texttt{hemt23@m.fudan.edu.cn}}
  \and
  Pangpang Liu\thanks{Department of Biostatistics, Yale University. Email: \texttt{pangpang.liu@yale.edu}}
  \and
  Will Wei Sun\thanks{Mitch Daniels School of Business, Purdue University. Email: \texttt{sun244@purdue.edu}.
  Corresponding author.}
}
\date{}

\begin{document}
\maketitle

\begin{abstract}
Chatbot Arena is a live platform that ranks large language models (LLMs) using human judgments of paired responses.
Human judgments are costly and noisy, so the platform must use them efficiently and reassess the reliability of its leaderboard as votes arrive.
Our Bayesian framework uses a joint posterior over model qualities to report rankings, quantify uncertainty, and plan comparison budgets.
At each step, we report the ranking that minimizes the posterior expected Kemeny distance. We define ranking credibility as the posterior probability that the report meets a specified accuracy target.
We propose Softmax Pairwise Risk (SPR), a consistent sampling policy that favors pairs contributing more to the current ranking risk.
Posterior predictive simulation forecasts the additional comparisons needed to reach a credibility target. 
Under exact inference, we give a lower bound on the posterior predictive probability
of reporting a ranking that meets the accuracy target within this budget.
The proposed framework supports a range of ranking targets, including top-$k$ identification and full ranking. 
Simulations and experiments on Chatbot Arena data show that SPR yields lower average ranking risk, higher terminal credibility, and higher exact recovery rates than the compared policies at matched budgets.
\end{abstract}


\section{Introduction}
\label{sec:introduction}

Chatbot Arena is a live platform for evaluating large language models (LLMs) through human preferences~\citep{Chiang2024}.
Users submit prompts, compare responses from two anonymous models, and vote for the response they prefer.
The platform updates its leaderboard as new comparisons arrive.
Alongside the overall leaderboard, Arena reports rankings for prompt categories such as math, coding, and creative writing.
It assigns category labels to users' prompts using heuristics or LLM classifiers and constructs each category leaderboard from the corresponding subset of pairwise comparisons~\citep{ArenaCategories2024}.
In this paper, we study the arena-style evaluation, 
\pang{with a particular focus on} the online ranking of LLMs from pairwise comparisons within a given population of prompts and users, either across the platform or within a category.

Updating a live leaderboard is a sequential evaluation process.
At each step, the platform displays the latest ranking, selects a pair of models from the evaluation set to generate answers for the next prompt, and observes the user's preference~\citep{Chiang2024}. 
In this context, human preference labels are often 
\pang{costly to obtain}. Therefore, 
\pang{efficiently} allocating comparisons is crucial to obtaining a reliable ranking within a fixed budget. 
\pang{Choosing which pair of models to compare at each step is an active sampling problem.}

A live leaderboard must also convey how much confidence users can place in the reported ranking.
Models with similar performance or few recorded comparisons can be difficult to distinguish even when the leaderboard assigns them distinct ranks.
Quantifying ranking uncertainty at each step shows whether the evidence supports the desired level of accuracy.
If uncertainty remains high, a forecast of the additional comparisons needed helps guide annotation spending.

As the pool of LLMs grows, the ranking targets also vary.
Existing work constructs overall LLM leaderboards~\citep{Chiang2024,Liu2026}, certifies top-$k$ model sets~\citep{Gao2026}, studies the identification and ordering of the top-$k$ agents~\citep{Lanctot2026}, and groups models into performance tiers~\citep{Ameli2025}.
Different ranking targets capture distinctions among the models at different levels of granularity.
Both the active sampling policy and the uncertainty quantification approach should be applicable and adaptable to flexible ranking targets. 

Existing methods address different parts of these problems.
Active sampling methods allocate comparisons to improve the precision of estimated win probabilities or model abilities~\citep{Chiang2024,Liu2026}, identify ordered groups of prescribed sizes~\citep{Heckel2019}, or balance full-ranking accuracy against annotation cost~\citep{Chen2016,Chen2022}. A complementary literature on ranking inference provides confidence intervals for individual ranks, joint confidence regions for the overall ranking, and sequential procedures for certifying top-$k$ membership~\citep{Gao2023,Klein2020,Gao2026}.

In arena-style evaluation, the ranking target determines which sources of uncertainty warrant further comparisons. Uncertainty about the relative order of models within the top $k$ can persist even when their membership is well established. Resolving that uncertainty is essential for ranking the top $k$ but has little value for top-$k$ identification. This distinction bears directly on both the allocation of comparisons and the assessment of ranking uncertainty.
Our objective is to use the same assessment of uncertainty in the requested ranking to guide the choice of the next model pair and to forecast how many additional comparisons are needed to reach a specified credibility level.

Our Bayesian framework uses a single posterior distribution to choose the next pair and
forecast how many more comparisons are needed to reach a specified level of credibility. The
ranking target determines the group sizes of an \emph{ordered partition}.
The partition orders models across groups and leaves their relative order within each group unspecified. For $M$ models, top-$k$ identification corresponds to two groups of sizes $k$ and $M-k$. Ranking within the top $k$ further divides the leading group into $k$ singletons, while full ranking assigns all $M$ models to singleton groups.

Prior information and historical comparisons determine the initial distribution of latent model qualities. As preference labels accumulate, the joint posterior over these qualities induces a posterior distribution over ordered partitions for each ranking target. We define \emph{ranking risk} as the posterior expected Kemeny distance between a proposed partition and the true partition, and report the partition that minimizes this risk. The distance averages pairwise disagreements, assigning unit cost to a reversal and half that cost when only one partition places the two models in the same group.

The pairwise decomposition of ranking risk motivates our Softmax Pairwise Risk (SPR) policy, which samples model pairs from a softmax distribution over their contributions to the current risk. The same posterior quantifies uncertainty in individual ranks and yields the \emph{ranking credibility}, the posterior probability that the reported partition lies within a specified Kemeny distance of the truth. A threshold on credibility defines a stopping rule. By simulating posterior predictive continuations under a given sampling policy, we forecast the additional comparison budget required to reach this threshold.

\begin{figure}[H]
\centering
\includegraphics[width=\linewidth]{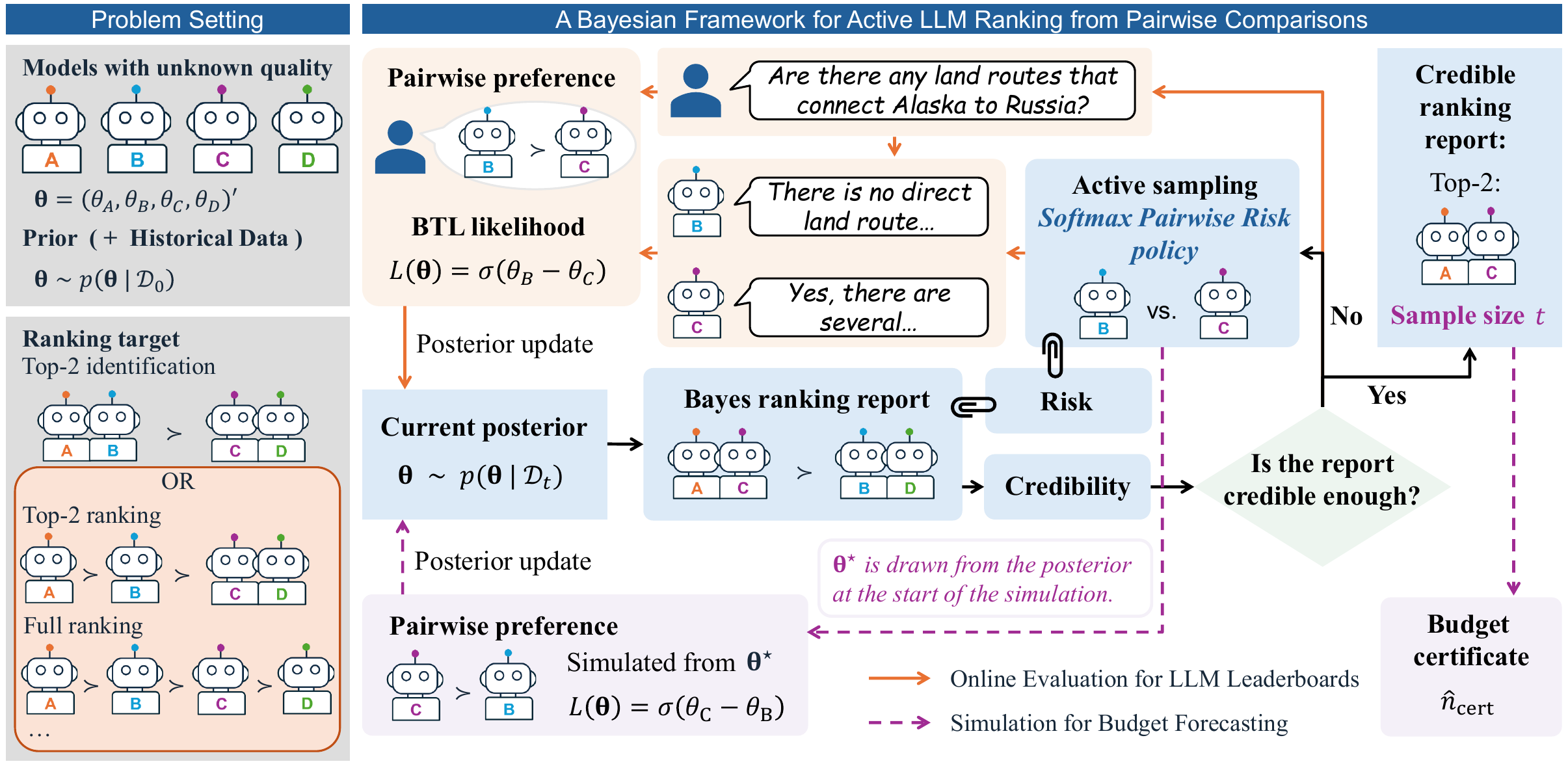}
\caption{Bayesian active ranking framework.}
\label{fig:bayesian-ranking-framework}
\vspace{-1em}
\end{figure}

We make three major contributions.
\begin{longlist}
\item[1.] \textbf{A unified Bayesian framework for sequential ranking estimation, uncertainty quantification, and budget planning.} The framework incorporates prior knowledge and historical comparisons into a posterior that supports estimation and inference for any ranking target represented by an ordered partition (Figure~\ref{fig:bayesian-ranking-framework}). We stop when the report reaches a
specified credibility level and give a lower bound on the posterior predictive probability of
reaching that level within the forecast budget.
\end{longlist}

\begin{figure}[H]
\centering
\includegraphics[width=\linewidth]{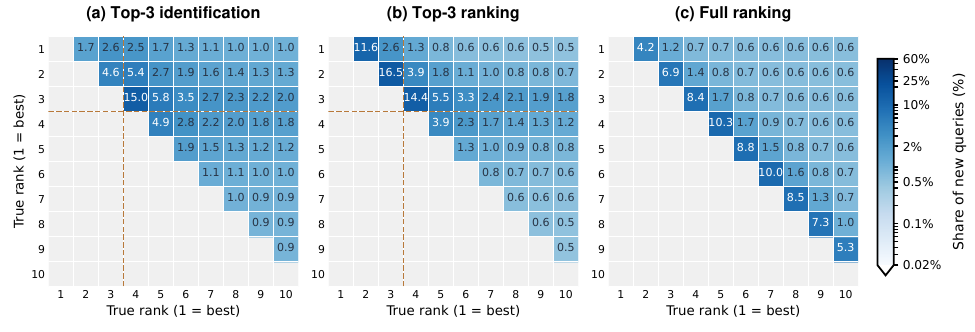}
\caption{SPR query distributions adapt to the ranking targets.}
\label{fig:spr-target-query-distributions}
\vspace{-1em}
\end{figure}

\begin{longlist}
\item[2.] \textbf{An active sampling policy that adapts to the ranking target.} SPR assigns higher sampling probabilities to pairs that contribute more to the current report’s risk, adapting to the ranking target, see Figure \ref{fig:spr-target-query-distributions}. With bounded inverse temperature and separated group boundaries, we
establish strong consistency of the reports under exact inference and characterize the limiting
sampling allocation.
\end{longlist}

\begin{longlist}
\item[3.] \textbf{Empirical evaluation of active ranking methods using simulated preferences and human judgments.} At matched comparison budgets in the simulations and a real Arena application, SPR has the lowest average ranking risk and the highest terminal credibility and exact recovery rate among the compared methods. 
\end{longlist}


\subsection{Related work}
\label{sec:related-work}

\subsubsection{LLM Evaluation from Human Preferences}

A leaderboard depends on the population of prompts and users it represents. \citet{Frick2025} estimate how model abilities vary with the prompt, and \citet{Li2026LowRank} exploit low-rank structure across tasks to infer task-specific ranks from sparse comparisons. We fix the evaluation population and ask how the requested ranking should guide the collection of new judgments. SELECT-LLM chooses which prompts to annotate to identify the best model for a task~\citep{Durmazkeser2026}, while \citet{Lanctot2026} consider joint selection of tasks and agents. At Chatbot Arena, users supply the prompts and the platform chooses the model pairs. \citet{Chiang2024} favor comparisons expected to narrow confidence intervals for pairwise win probabilities, while \citet{Liu2026} use A- and D-optimality criteria based on the Fisher information for model abilities. Given the same votes, these criteria are unchanged whether the platform ranks all models or identifies the top three. In our ten-model Arena application, the estimated ability gap between fourth and fifth place is smaller than that between third and fourth (Table~\ref{tab:arena10-theta}). Swapping either adjacent pair introduces one reversal in the full ranking, but only the swap between third and fourth changes the top-three set. Our proposed SPR scores each pair by its contribution to the posterior risk of the requested ranking, so its sampling probabilities can change with the ranking target.

\subsubsection{Active Ranking and Sequential Design}

\citet{Mohajer2017} develop a tournament-and-heap procedure (TOP) for identifying and ordering the top $k$ items. \citet{Heckel2019} allow ordered groups of any prescribed sizes. Their active ranking procedure and Hamming-LUCB~\citep{Heckel2018} estimate Borda scores by comparing each selected item with a uniformly sampled opponent. Under the BTL model, Borda scores and latent abilities induce the same ordering. Suppose two of $M$ models compete for the last place in the top $k$. With uniform opponent sampling, selecting one gives only a $1/(M-1)$ chance of drawing the other. SPR selects the pair jointly and can favor a direct comparison between the two contenders.

\citet{Maystre2017} compare repeated Quicksort with a Bayesian rule that maximizes expected information gain about latent scores. A comparison between two models well below the cutoff may reveal much about their scores and little about top-$k$ membership. \citet{Xu2026} weight the information in a comparison by uncertainty about each item's top-$k$ membership. This weight can be small even when the order within the top $k$ remains highly uncertain. On a leaderboard with performance tiers~\citep{Ameli2025}, several boundaries can matter at once. SPR accounts for all prescribed boundaries through the posterior probabilities that one model ranks above, below, or in the same group as the other.

For full rankings, \citet{Chen2016} approximate the expected one-step gain in ranking accuracy under a fixed budget. \citet{Chen2022} jointly design sampling and stopping rules to balance comparison costs against terminal Kendall distance. Our loss counts the same reversals and assigns half that cost when only one partition groups the two models together. A direct one-step lookahead would require solving a new ranking problem for each possible outcome of every candidate comparison. SPR avoids this computation by using each pair's contribution to the current report's posterior expected loss.

\subsubsection{Uncertainty Quantification for Individual Ranks and Overall Rankings}

A top-$k$ set can be well determined even when individual ranks remain uncertain. Arena reports score intervals and ranges of plausible ranks~\citep{Chiang2024,ArenaRanking2025}. \citet{Gao2023} derive rank intervals from pairwise comparisons, and \citet{Fan2025} obtain simultaneous intervals from the winners of multiway comparisons. Uncertainty about the ordering as a whole can be expressed through joint confidence regions~\citep{Klein2020}, confidence diagrams for contextual rankings~\citep{Wang2025Confidence}, or simultaneous rank sets for a given prompt~\citep{Avelar2026}. For benchmark leaderboards, \citet{Gao2026} provide top-$k$ certificates and simultaneous rank intervals with familywise error control across updates.

A confidence region can establish top-$k$ membership if every ordering in the region yields the same set. When the orderings disagree, the region alone assigns no probabilities to the competing sets. \citet{Vitelli2018} use a Bayesian Mallows model to compute posterior probabilities of individual items belonging to the top $k$. We ask for the probability that the entire reported partition lies within a specified Kemeny distance of the truth. Pairwise posterior probabilities suffice to compute expected loss, but the probability of meeting this tolerance also depends on how the disagreements occur together. Ranking credibility aggregates posterior mass over all orderings that yield an acceptable partition. We stop when credibility reaches a prespecified threshold. A platform that commissions judgments in advance also needs to know how many to request. We forecast this number by simulating future comparisons under the chosen sampling policy. Our Theorem~\ref{thm:planning} gives a lower bound on the posterior predictive probability of meeting the accuracy target within the forecast budget.

\section{Bayesian Ranking Framework}
\label{sec:framework}

We first specify the comparison model and ranking target. We then show how to update the posterior as judgments arrive, choose a ranking, and assess its credibility. Sections~\ref{sec:policy} and~\ref{sec:planning} use this posterior to select pairs and forecast the remaining comparison budget.

\subsection{Preliminaries}
\label{sec:preliminaries}

\paragraph*{BTL Model}

For $M$ models, let $\boldsymbol{\theta}=(\theta_1,\ldots,\theta_M)\in\mathbb R^M$ denote their unknown latent qualities.
Let $\mathcal Q:=\{(i,j)\in\mathbb Z^2:1\le i<j\le M\}$ denote the query set. At time $t=1,2,\ldots$, compare models $(i_t,j_t)\in\mathcal Q$, and let $Y_t=1$ indicate a preference for $i_t$ over $j_t$. We use the Bradley--Terry--Luce (BTL) observation model~\citep{Bradley1952,Luce1959},
\begin{equation}
Y_t\mid i_t,j_t,\boldsymbol{\theta}\sim\Bern\{\sigma(\theta_{i_t}-\theta_{j_t})\},
\qquad \sigma(u)=\frac{1}{1+e^{-u}}.
\label{eq:likelihood}
\end{equation}

Under the BTL model in~\eqref{eq:likelihood}, the sign of $\theta_i-\theta_j$ determines which model is more likely to be preferred, while its magnitude determines the ambiguity of the comparison. When $|\theta_i-\theta_j|$ is small, either model wins with probability close to $1/2$. As the gap grows, preferences increasingly favor the higher-quality model. This model is widely used for ranking from pairwise judgments, including crowdsourced preference aggregation~\citep{Chen2016} and LLM evaluation in Chatbot Arena~\citep{Chiang2024}.
Adding a common constant to the qualities leaves every win probability unchanged. Conversely, the log odds of a win recover the corresponding quality difference. The collection of win probabilities therefore determines the ranking up to ties.

While we instantiate the framework with the BTL model to match Chatbot Arena, it extends naturally to general preference models. For example, Thurstone's probit model replaces the logistic link with a Gaussian cumulative distribution function~\citep{Thurstone1927}. Nonparametric comparison models instead allow pairwise probabilities without a specified link and can rank models by their average probability of beating an opponent~\citep{Heckel2019}. 

\paragraph*{Ordered Partitions}

Ordered partitions provide a common representation for ranking targets among $M$ models, including full ranking, top-$k$ identification, ranking within the top $k$, and performance tiers. 
An ordered partition ranks groups of models and treats models within a group as equivalent for the purpose of reporting.

Integer cut points specify the ranking target $\mathbf k:=(k_0,\ldots,k_L)\in\mathbb Z^{L+1}$, where $0=k_0<k_1<\cdots<k_L=M$, $2\le L\le M$.
Top-$k$ identification uses $\mathbf k=(0,k,M)$, while ranking within the top $k$ uses $(0,1,\ldots,k,M)$.
For full ranking, set $L=M$ and $\mathbf k=(0,1,\ldots,M)$.
For a specific ranking target $\mathbf k$, let $\mathcal A_{\mathbf k}$ denote the space of possible ordered partitions.
\[
\mathcal A_{\mathbf k}:=
\left\{(A_1,\ldots,A_L):
\begin{array}{l}
\bigcup_{\ell=1}^L A_\ell=\{1,\ldots,M\},\\
A_p\cap A_q=\varnothing\quad(p\ne q),\\
|A_\ell|=k_\ell-k_{\ell-1}\quad(1\le\ell\le L)
\end{array}\right\}.
\]

The cut points fix the number of positions in each group. The unknowns are the identities of the models occupying those positions. A within-group tie records the resolution of the requested ranking and permits distinct latent qualities within the group.

\begin{definition}[Ranking Map]
\label{def:ranking-map}
Let $\xi:\{1,\ldots,M\}\to\{1,\ldots,M\}$ be a permutation that orders the coordinates of $\boldsymbol{\theta}$ in decreasing order, breaking ties by increasing model index,
\[
\theta_{\xi(1)}\ge\cdots\ge\theta_{\xi(M)}.
\]
For a ranking target $\mathbf k$, define $\cS_{\mathbf k}:\mathbb R^M\to\mathcal A_{\mathbf k}$ by
\[
\begin{aligned}
\cS_{\mathbf k}(\boldsymbol{\theta})
&:=(S_1(\boldsymbol{\theta}),\ldots,S_L(\boldsymbol{\theta})),\\
S_\ell(\boldsymbol{\theta})
&:=\{\xi(k_{\ell-1}+1),\ldots,\xi(k_\ell)\},\qquad \ell=1,\ldots,L.
\end{aligned}
\]
\end{definition}

The ranking map $\cS_{\mathbf k}$ in Definition~\ref{def:ranking-map} partitions the models with latent qualities $\boldsymbol{\theta}$ into $L$ groups according to their ranks.
We represent uncertainty about the latent qualities $\boldsymbol{\theta}$ by a probability measure on $(\mathbb R^M, \mathcal B(\mathbb R^M))$. This makes $\cS_{\mathbf k}(\boldsymbol{\theta})$ a random ordered partition with a discrete probability distribution on the finite set $\mathcal A_{\mathbf k}$.

\begin{figure}[H]
\centering
\includegraphics[width=\linewidth]{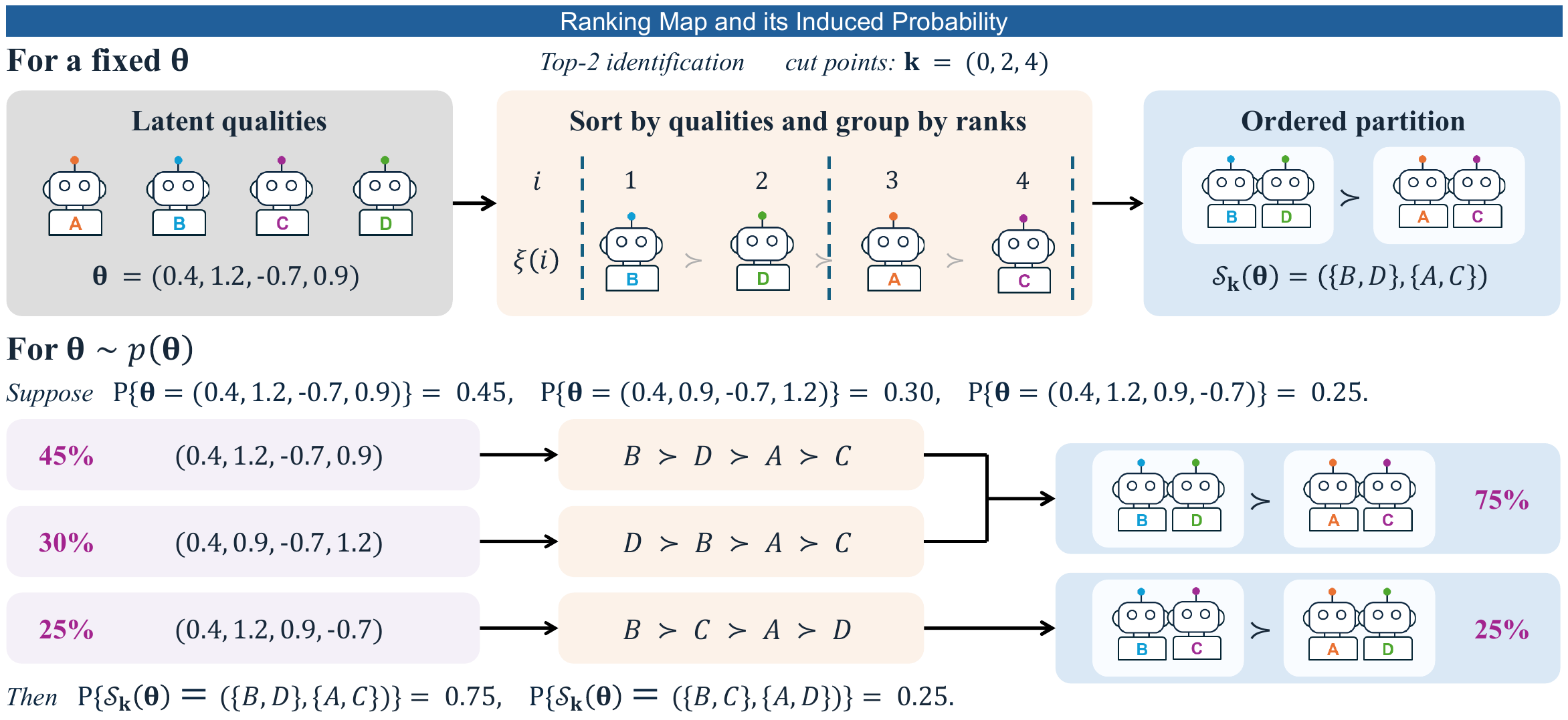}
\caption{The ranking map and its induced distribution illustrated with an example of a top-2 identification problem.}
\label{fig:ranking-map-distribution}
\end{figure}

A partition receives the combined probability of all complete orders consistent with its groups. In particular, rearranging models within a group leaves the partition unchanged. Uncertainty about such rearrangements disappears when we pass from the full ordering to the requested partition. See Figure \ref{fig:ranking-map-distribution} for an illustration of the top-2 identification case.

\paragraph*{Kemeny Distance}
For a fixed target $\mathbf k$, the Kemeny distance $d_{\mathbf k}(A,B)$ measures the disagreement between two ordered partitions $A, B \in \mathcal A_{\mathbf k}$.
The order of model pair $(i,j)$ in an ordered partition $A=(A_1,\ldots,A_L)\in\mathcal A_{\mathbf k}$ is denoted by $o_A(i,j):=\operatorname{sign}(q-p)$ for $i\in A_p$ and $j\in A_q$.
$o_A(i,j)=1$ places $i$ ahead of $j$, $-1$ places $j$ ahead of $i$, and $0$ assigns the two models to the same group. These three values encode all the distinctions the report makes about the pair. Taken over all pairs, they determine the ordered partition. Following \citet{KemenySnell1962}, we define the normalized distance $d_{\mathbf k}:\mathcal A_{\mathbf k}\times\mathcal A_{\mathbf k}\to[0,1]$
\begin{equation}
d_{\mathbf k}(A,B):=\frac{1}{2|\mathcal Q|}\sum_{(i,j)\in\mathcal Q}|o_A(i,j)-o_B(i,j)|.
\label{eq:kemeny-distance}
\end{equation}
The factor $1/2$ sets the cost of reversing a strict order to one. Replacing a strict order by a tie, or a tie by a strict order, costs one half. Two partitions agree on a pair whenever they assign it the same relation, regardless of how far apart the groups lie. Dividing by $|\mathcal Q|$ gives the expected disagreement on a pair drawn uniformly from all model pairs. This weighting gives each pair the same influence on the distance even when the sampling policy observes some pairs much more frequently than others.

\begin{remark}[Relation to Membership Errors in Top-$k$ Identification]
\label{rem:kemeny-membership}
For top-$k$ identification, $\mathbf k=(0,k,M)$. Let $h=|A_1\setminus B_1|=|B_1\setminus A_1|$ denote the number of incorrect selections when $A_1$ is the reported set and $B_1$ is the true set. The distance in~\eqref{eq:kemeny-distance} reduces to
\[
d_{\mathbf k}(A,B)=\frac{h^2+\tfrac12(2h)(M-2h)}{|\mathcal Q|}
=\frac{h(M-h)}{|\mathcal Q|}.
\]
Indeed, each incorrectly selected model and each omitted model form a pair whose order is reversed, giving $h^2$ reversals. Each of the $2h$ models whose membership changes also forms a pair with each of the $M-2h$ models whose membership is unchanged. These pairs are tied in one partition and strictly ordered in the other, contributing half a unit each. Since $h\le\min(k,M-k)\le M/2$, the Kemeny distance is strictly increasing in the number of incorrect selections.
\end{remark}

\begin{remark}[Relation to Kendall's Tau Distance]
\label{rem:kemeny-special-cases}
For full ranking, $\mathbf k=(0,1,\ldots,M)$. The distance in~\eqref{eq:kemeny-distance} then reduces to
\[
d_{\mathbf k}(A,B)
=\frac{\sum_{(i,j)\in\mathcal Q}\ind\{o_A(i,j)\ne o_B(i,j)\}}{|\mathcal Q|}
=\frac{1-\tau(A,B)}{2},
\]
where $\tau(A,B)$ is Kendall's rank correlation coefficient~\citep{Kendall1938}. Thus the Kemeny distance $d_{\mathbf k}$ is exactly the normalized Kendall tau distance, which counts the proportion of pairs ordered differently by the two rankings.
Hence $d_{\mathbf k}$ extends normalized Kendall distance to ordered partitions. It gives a natural loss function that can be applied to different ranking targets, including top-$k$ identification, top-$k$ ranking, \pang{and} performance tiers. 
\end{remark}

\subsection{Bayesian Ranking Framework}
\label{sec:decision-process}

Let $p(\boldsymbol{\theta})$ denote a proper joint prior density with respect to Lebesgue measure on $\mathbb R^M$, which guarantees $\Prob_{\boldsymbol{\theta}\sim p(\cdot)}(\theta_i=\theta_j)=0$ for all $i\ne j$. The default prior is $\boldsymbol{\theta}\sim\mathcal N(0,\sigma_0^2I)$, with the specified prior scale $\sigma_0>0$ held fixed throughout evaluation.

Let $\cD_0 := ((i_{0,k},j_{0,k},Y_{0,k}))_{k=1}^{n_0}$ denote the indexed comparison records available before sequential acquisition, with each record satisfying $(i_{0,k},j_{0,k})\in\mathcal Q$ and $Y_{0,k}\in\{0,1\}$. 
If there are no historical comparisons, $\cD_0=\varnothing$. 
Under the likelihood in~\eqref{eq:likelihood}, the initial posterior density at $t=0$ is
\begin{equation}
p(\boldsymbol{\theta}\mid\cD_0)
\propto p(\boldsymbol{\theta})
\prod_{(i,j,y)\in\cD_0}
\sigma(\theta_i-\theta_j)^y
\{1-\sigma(\theta_i-\theta_j)\}^{1-y}.
\label{eq:posterior}
\end{equation}

At time $t\ge1$, select a new pair for comparison according to $(i_t,j_t)\sim\pi_t(\cdot)$, where $\pi_t$ is a probability mass function on $\mathcal Q$ determined by $\cD_{t-1}$.
After observing $Y_t$, append the record to obtain $\cD_t:=(\cD_0,(i_s,j_s,Y_s)_{s=1}^t)$, retaining repeated records as separate observations. The posterior updates as
\begin{equation}
p(\boldsymbol{\theta}\mid\cD_t)
\propto p(\boldsymbol{\theta}\mid\cD_{t-1})
\sigma(\theta_{i_t}-\theta_{j_t})^{Y_t}
\{1-\sigma(\theta_{i_t}-\theta_{j_t})\}^{1-Y_t}.
\label{eq:transition}
\end{equation}
Conditional on the observed history, the selection probability $\pi_t(i_t,j_t)$ is the same for every candidate quality vector. It cancels when the posterior is normalized. The policy affects inference through the contrasts that the data measure and the frequency with which they are measured. The resulting posterior can be used for several choices of $\mathbf k$ by applying the corresponding ranking maps.

\subsubsection{Bayes Ranking Report}

At each time $t$, the evaluator reports a ranking $\widehat\cS_{\mathbf k,t}\in\mathcal A_{\mathbf k}$ for the target $\mathbf k$ based on the current posterior. 
Following the Bayes decision rule of minimizing posterior expected loss~\citep{Berger1985}, the report minimizes the expected Kemeny distance~\eqref{eq:kemeny-distance} to $\cS_{\mathbf k}(\boldsymbol{\theta})$. Its expected error is quantified by the risk $R_t$.

\begin{definition}[Bayes Ranking Report and Its Risk] \label{def:bayes-ranking-report}
For a fixed target $\mathbf k$ and data $\cD_t$, define the Bayes ranking report and its risk by
\begin{equation}
\begin{aligned}
\widehat\cS_{\mathbf k,t}
&\in\argmin_{A\in\mathcal A_{\mathbf k}}\E_{\boldsymbol{\theta}\sim p(\cdot\mid\cD_t)}[d_{\mathbf k}(A,\cS_{\mathbf k}(\boldsymbol{\theta}))],\\
R_t
&:=\E_{\boldsymbol{\theta}\sim p(\cdot\mid\cD_t)}[d_{\mathbf k}(\widehat\cS_{\mathbf k,t},\cS_{\mathbf k}(\boldsymbol{\theta}))].
\end{aligned}
\label{eq:report}
\end{equation}
\end{definition}

One can view~\eqref{eq:report} as a weighted consensus problem. Each possible partition contributes its distance to the proposed report, weighted by its posterior probability. A report can therefore have small risk when posterior mass is spread over many partitions that are close to it. Minimizing over $\mathcal A_{\mathbf k}$ ensures that the pairwise decisions form a single ordering with the prescribed group sizes.

The ranking map depends on which side of each cut point a model falls \pang{on}. Averaging its quality first can obscure this information, so the Bayes ranking report can differ from the ranking induced by the posterior mean $\cS_{\mathbf k}(\boldsymbol{\hat{\theta}})$ where $\boldsymbol{\hat{\theta}} = \E_{\boldsymbol{\theta}\sim p(\cdot\mid\cD_t)}[\boldsymbol{\theta}]$. 

\begin{remark}[Tie-Breaking for Bayes Reports]
\label{rem:bayes-report-ties}
Distinct reports can have the same posterior expected Kemeny distance even when the latent qualities are almost surely distinct. The minimizer in~\eqref{eq:report} may therefore be nonunique.

Common tie-breaking rules select the lexicographically first minimizing report under a fixed model-index convention, choose the minimizing report closest to the previous report in Kemeny distance (with a fixed fallback for further ties), or sample uniformly from the minimizing set. Every such rule preserves the minimum Bayes risk $R_t$, provided it selects only exact minimizers. The chosen report can nevertheless change individual pairwise risk contributions and subsequent SPR sampling probabilities. We use a fixed deterministic tie-breaking rule throughout.
\end{remark}

\subsubsection{Uncertainty Quantification and Credible Stopping}

For an error tolerance $\epsilon\in[0,1]$, we define the \emph{credibility} of the Bayes ranking report in Definition~\ref{def:bayes-ranking-report} by
\begin{equation}
\Gamma_{t,\epsilon}
:=\Prob_{\boldsymbol{\theta}\sim p(\cdot\mid\cD_t)}\!\left\{d_{\mathbf k}(\widehat\cS_{\mathbf k,t},\cS_{\mathbf k}(\boldsymbol{\theta}))\le\epsilon\right\}.
\label{eq:credibility}
\end{equation}

At $\epsilon=0$, this is the posterior probability that the reported partition equals $\cS_{\mathbf k}(\boldsymbol{\theta})$.
As $\epsilon$ varies, $\Gamma_{t,\epsilon}$ traces the posterior distribution function of the distance between the report and the true partition. Its upper tail gives the probability of exceeding each tolerance. Since the distance lies in $[0,1]$, integrating this tail recovers the ranking risk,
\[
R_t=\int_0^1 \bigl(1-\Gamma_{t,\epsilon}\bigr)\,d\epsilon.
\]
Risk therefore summarizes disagreement across all tolerances. Stopping focuses on the tail probability at the particular tolerance specified for publication. 
For a specified $\delta\in(0,1)$, we can stop sampling as soon as the report meets the credibility target $\Gamma_{t,\epsilon}\ge1-\delta$.
Algorithm~\ref{alg:credible-stopping} combines posterior updating, ranking reports, and credible stopping for a general sampling policy $\pi=(\pi_t)_{t\ge1}$ on $\mathcal Q$. 

\begin{algorithm}[H]
\caption{Ranking with Credible Stopping}
\label{alg:credible-stopping}
\begin{algorithmic}[1]
\Require Prior $p(\boldsymbol{\theta})$, initial data $\cD_0$, cut points $\mathbf k$, sampling policy $\pi$
\Require Error tolerance $\epsilon\in[0,1]$ and credibility target $1-\delta$, with $\delta\in(0,1)$
\State $t\gets0$
\State Compute $p(\boldsymbol{\theta}\mid\cD_0)$ using \eqref{eq:posterior}
\State Compute $\widehat\cS_{\mathbf k,0}$ using \eqref{eq:report}
\State Compute $\Gamma_{0,\epsilon}$ using \eqref{eq:credibility}
\While{$\Gamma_{t,\epsilon}<1-\delta$} \label{line:loop_start}
  \State $t\gets t+1$
  \State Obtain $\pi_t$ from $\cD_{t-1}$ under the sampling policy $\pi$
  \State Draw $(i_t,j_t)\sim\pi_t(\cdot)$ and observe $Y_t$
  \State Append $(i_t,j_t,Y_t)$ to $\cD_{t-1}$ to form $\cD_t$
  \State Update $p(\boldsymbol{\theta}\mid\cD_t)$ using \eqref{eq:transition}
  \State Compute $\widehat\cS_{\mathbf k,t}$ using \eqref{eq:report}
  \State Compute $\Gamma_{t,\epsilon}$ using \eqref{eq:credibility}
\EndWhile \label{line:loop_end}
\State \Return $\widehat\cS_{\mathbf k,t}$, $\Gamma_{t,\epsilon}$, $t$
\end{algorithmic}
\end{algorithm}
The posterior also supports \emph{credible regions} for individual ranks or the entire ranking.
For $\eta\in(0,1)$, choose the smallest $\epsilon_{\eta}$ such that $\Gamma_{t,\epsilon_{\eta}}\ge1-\eta$. Then $\{A\in\mathcal A_{\mathbf k}: d_{\mathbf k}(\widehat\cS_{\mathbf k,t},A)\le\epsilon_{\eta}\}$ is a $1-\eta$ credible region for the true partition at time $t$.

For individual ranks, let $q_{i,t}(\alpha):=\min\{r\in\{1,\ldots,M\}:\allowbreak
\Prob_{\boldsymbol{\theta}\sim p(\cdot\mid\cD_t)}\{\xi^{-1}(i)\le r\}\ge \alpha\}$ denote the posterior $\alpha$-quantile of model $i$'s rank $\xi^{-1}(i)$ (Definition~\ref{def:ranking-map}), for $\alpha\in(0,1)$.
For $\eta\in(0,1)$, $\{q_{i,t}(\eta/2),\ldots,q_{i,t}(1-\eta/2)\}$ is a marginal $1-\eta$ credible interval.
The interval for model $i$ pools all orders that place $i$ within its endpoints. The distance-based credible region for the partition collects complete group assignments within a given distance of the report. Its posterior mass accounts jointly for the dependence among ranks induced by the common quality vector and the fixed group sizes.

\subsection{Gaussian Posterior Approximation}
\label{sec:posterior-approximation}

After each comparison, we update the ranking report and reassess its risk and credibility. These calculations require repeated integration with respect to the BTL posterior in~\eqref{eq:transition}, which generally has no closed form. The computational cost is particularly important for budget forecasting, where the same calculations recur along many simulated continuations.

The BTL likelihood and our Gaussian prior make the Laplace approximation especially convenient. Each comparison contributes a concave function of a single quality difference to the log likelihood. The Gaussian prior makes the log posterior strictly concave, so it has a unique mode. As new comparisons arrive, the previous mode provides a natural starting point for the next optimization.
We use a Laplace approximation~\citep{TierneyKadane1986}, $p(\boldsymbol{\theta}\mid\cD_t)\approx\mathcal N(\boldsymbol{\theta};\mu,\Sigma)$, where
\[
\begin{aligned}
\mu&:=\argmax_{\boldsymbol{\theta}\in\mathbb R^M}\log p(\boldsymbol{\theta}\mid\cD_t),\\
\Sigma&:=\left[-\left.\nabla_{\boldsymbol{\theta}}^2\log p(\boldsymbol{\theta}\mid\cD_t)\right|_{\boldsymbol{\theta}=\mu}\right]^{-1}.
\end{aligned}
\]

A quadratic expansion of the log posterior at its mode yields a joint Gaussian approximation that retains the dependence among model qualities through $\Sigma$. This dependence matters for ranking because the uncertainty in $\theta_i-\theta_j$ depends on the covariance of the two qualities. For fixed marginal variances, a positive covariance reduces the variance of their difference.

For any ordered partition target, we can reuse the same Gaussian integration points to evaluate the expected Kemeny distance of candidate reports and estimate the credibility of the selected report. Full ranking admits a further simplification. Since every quality difference is Gaussian under the approximation, sorting the posterior means gives a Bayes ranking report, and univariate Gaussian tail probabilities give its risk.

\begin{proposition}[Bayes Report under a Gaussian Posterior]
\label{prop:gaussian-bayes-report}
Suppose $\boldsymbol{\theta}\mid\cD_t\sim\mathcal N(\mu,\Sigma)$ with $\Sigma\succ0$, and let $\mathbf k=(0,1,\ldots,M)$. Let $(i_1,\ldots,i_M)$ be a permutation with $\mu_{i_1}\ge\cdots\ge\mu_{i_M}$, breaking ties by a fixed rule. Then $A=(\{i_1\},\ldots,\{i_M\})$ is a Bayes ranking report in~\eqref{eq:report}, with risk
\begin{equation}
R_t=\frac1{|\mathcal Q|}\sum_{(i,j)\in\mathcal Q}
\Phi\!\left(-\frac{|\mu_i-\mu_j|}
{\sqrt{\Sigma_{ii}+\Sigma_{jj}-2\Sigma_{ij}}}\right),
\label{eq:gaussian-ranking-risk}
\end{equation}
where $\Phi$ is the standard normal distribution function.
\end{proposition}

The proof is in Appendix~\ref{app:gaussian-bayes-report}.
Each summand in~\eqref{eq:gaussian-ranking-risk} is the probability that the quality difference has the opposite sign to the reported order. The sign of the mean difference selects the preferred order, while the standardized magnitude determines its contribution to risk. All preferred orders can be attained simultaneously by sorting $\mu$. Although computing ranking risk requires only univariate Gaussian probabilities, computing
ranking credibility generally requires multivariate integration. For $\epsilon=0$, it amounts to evaluating the joint posterior probability that all adjacent model qualities follow the reported order.


\section{Active Sampling}
\label{sec:policy}
In this section, we propose an active sampling policy to efficiently collect pairwise comparisons in the evaluation process. 
The goal is to actively select pairs 
\pang{to compare} at each step so as to achieve more accurate and credible rankings with fewer comparisons.
\pang{In particular,} we aim to develop a unified sampling policy that takes into account the specifics of different ranking targets. 

\subsection{Softmax Pairwise Risk Policy}
The Kemeny distance in~\eqref{eq:kemeny-distance} is an average of pairwise disagreements. For a fixed ranking target $\mathbf k$ and history $\cD_t$, taking the posterior expectation term by term in~\eqref{eq:report} therefore decomposes the ranking risk of the Bayes report $\widehat\cS_{\mathbf k,t}$ as
\(
R_t=\frac{1}{|\mathcal Q|}\sum_{(i,j)\in\mathcal Q}r_{ij,t},
\)
where the \emph{pairwise risk} $r_{ij,t}$ is the posterior expected disagreement between the reported and true relations of models $i$ and $j$. For each $(i,j)\in\mathcal Q$, this risk is
\begin{equation}
\begin{aligned}
r_{ij,t}
&:=\frac12\E_{\boldsymbol{\theta}\sim p(\cdot\mid\cD_t)}\!\left[\left|o_{\widehat\cS_{\mathbf k,t}}(i,j)
-o_{\cS_{\mathbf k}(\boldsymbol{\theta})}(i,j)\right|\right]\\
&=\begin{cases}
\Prob\{o_{\cS_{\mathbf k}(\boldsymbol{\theta})}(i,j)=-1\mid\cD_t\}
+\tfrac12\Prob\{o_{\cS_{\mathbf k}(\boldsymbol{\theta})}(i,j)=0\mid\cD_t\},
&o_{\widehat\cS_{\mathbf k,t}}(i,j)=1,\\[1mm]
\tfrac12\Prob\{|o_{\cS_{\mathbf k}(\boldsymbol{\theta})}(i,j)|=1\mid\cD_t\},
&o_{\widehat\cS_{\mathbf k,t}}(i,j)=0,\\[1mm]
\Prob\{o_{\cS_{\mathbf k}(\boldsymbol{\theta})}(i,j)=1\mid\cD_t\}
+\tfrac12\Prob\{o_{\cS_{\mathbf k}(\boldsymbol{\theta})}(i,j)=0\mid\cD_t\},
&o_{\widehat\cS_{\mathbf k,t}}(i,j)=-1.
\end{cases}
\end{aligned}
\label{eq:pairwise-risk}
\end{equation}

For models assigned to the same group, the pairwise risk is half the posterior probability that the true partition separates them. For models assigned to different groups, a reversal carries twice the weight of a tie. Thus the same posterior over model qualities can give rise to different pairwise risks across ranking targets (Figure~\ref{fig:spr-target-query-distributions}). Since each comparison updates the joint posterior, it can change the risks of pairs other than the one observed.

This decomposition suggests assigning higher sampling probabilities to pairs that contribute more to the current ranking risk. The softmax distribution preserves this ordering for positive inverse temperatures while giving every pair a positive probability of selection.

\begin{definition}[Softmax Pairwise Risk Sampling]
\label{def:spr-policy}
Fix a ranking target $\mathbf k$ and a deterministic tie-breaking rule for the Bayes report. For each $t\ge1$, let $c_t\in[0,\infty)$ be a measurable function of $\cD_{t-1}$. The \emph{Softmax Pairwise Risk (SPR) policy} $\pi=(\pi_t)_{t\ge1}$ draws $(i_t,j_t)$ according to the conditional distribution
\begin{equation}
\pi_t(i,j)
:=\Prob\{(i_t,j_t)=(i,j)\mid\cD_{t-1}\}
=\frac{\exp\{c_t\,r_{ij,t-1}\}}
{\sum_{(u,v)\in\mathcal Q}\exp\{c_t\,r_{uv,t-1}\}},
\qquad (i,j)\in\mathcal Q,
\label{eq:policy}
\end{equation}
where $r_{ij,t-1}$ is given by~\eqref{eq:pairwise-risk}.
\end{definition}

In Definition~\ref{def:spr-policy}, the inverse temperature $c_t$ in~\eqref{eq:policy} controls sampling concentration and can vary across steps. Larger values favor high-risk pairs more strongly, while smaller values bring the distribution closer to uniform.
The log odds of selecting $(i,j)$ over $(u,v)$ equal $c_t(r_{ij,t-1}-r_{uv,t-1})$. Thus the same inverse temperature can produce markedly different allocations as the spread of the pairwise risks changes.

For full ranking under the Gaussian approximation, each $r_{ij,t}$ is the corresponding summand in~\eqref{eq:gaussian-ranking-risk}. Hence SPR scores can also be computed analytically.

When $(c_t)_{t\ge1}$ is uniformly bounded, SPR keeps the sampling probability of every pair bounded away from zero. With strictly separated group boundaries, this exploration yields posterior consistency for the requested ranking and vanishing Bayes risk, which in turn determine the limiting allocation.

Let $\boldsymbol{\theta}^\star=(\theta_1^\star,\ldots,\theta_M^\star)\in\mathbb R^M$ denote the fixed true latent quality vector in the BTL model~\eqref{eq:likelihood}.

\begin{assumption}[Cut-Point Separation]
\label{ass:spr-cut-point}
Let $\theta^\star_{(1)}\ge\cdots\ge\theta^\star_{(M)}$ be the decreasingly ordered coordinates of $\boldsymbol{\theta}^\star$. The true scores satisfy
\[
\theta^\star_{(k_\ell)}>\theta^\star_{(k_\ell+1)},
\qquad \ell=1,\ldots,L-1.
\]
\end{assumption}

Strict separation of the true qualities at the prescribed cut points ensures that the true ordered partition $\cS^\star:=\cS_{\mathbf k}(\boldsymbol{\theta}^\star)$ is well defined and unique.
Separation makes the ranking map locally constant at the truth. Any perturbation smaller in maximum absolute coordinate than half the smallest boundary gap preserves all group memberships, even if it changes the order within a group. This stability allows posterior concentration for quality differences to imply exact recovery of the partition.

A similar separation condition appears in \citet{Heckel2019}, who require strict inequalities in Borda scores only at the boundaries of the prescribed groups. Under the BTL model, Borda scores and latent qualities induce the same ordering, making their condition equivalent to Assumption 1. For top-\(k\) identification, this assumption reduces to 
\pang{a positive quality gap} between the \(k\)th and \((k+1)\)th models commonly studied in the literature on top-\(k\) rank aggregation \citep{Chen2019Spectral}.

\begin{theorem}[Strong Consistency of SPR Reports]
\label{thm:spr-consistency}
Fix $2\le M<\infty$, a ranking target $\mathbf k$, and a finite initial comparison dataset $\cD_0$. Use the prior $\mathcal N(0,\sigma_0^2I_M)$ with fixed $0<\sigma_0<\infty$, exact posterior updates, and exact Kemeny Bayes reports~\eqref{eq:report} with a fixed tie-breaking rule. Starting from $\cD_0$, acquire comparisons indefinitely by the SPR policy~\eqref{eq:policy}, using the exact pairwise risks~\eqref{eq:pairwise-risk}. At each $t\ge1$, choose $c_t$ based on $\cD_{t-1}$ with $0\le c_t\le\bar c<\infty$, sample $(i_t,j_t)\mid\cD_{t-1}\sim\pi_t$, and observe a BTL outcome generated by the fixed true vector $\boldsymbol{\theta}^\star\in\mathbb R^M$:
\[
Y_t\mid\cD_{t-1},i_t,j_t
\sim\Bern\{\sigma(\theta_{i_t}^\star-\theta_{j_t}^\star)\}.
\]
If $\boldsymbol{\theta}^\star$ satisfies Assumption~\ref{ass:spr-cut-point}, define the true ordered partition by $\cS^\star:=\cS_{\mathbf k}(\boldsymbol{\theta}^\star)$. Then
\begin{equation}
\begin{aligned}
&\exists\,T<\infty\ \text{such that }\ 
\widehat\cS_{\mathbf k,t}=\cS^\star\quad\text{for all }t\ge T,\quad\text{a.s.},\\
&\Prob_{\boldsymbol{\theta}\sim p(\cdot\mid\cD_t)}\{\cS_{\mathbf k}(\boldsymbol{\theta})=\cS^\star\}\xrightarrow{\mathrm{a.s.}}1,\\
&R_t\xrightarrow{\mathrm{a.s.}}0,\qquad\text{as }t\to\infty.
\end{aligned}
\label{eq:spr-consistency}
\end{equation}
\end{theorem}

The first conclusion concerns eventual recovery of the true partition along a sample path. The second concerns the posterior support for that partition. Together they imply $\Gamma_{t,0}\to1$ almost surely, so every fixed credibility threshold below one is eventually reached under the assumptions of the theorem. The proof of Theorem~\ref{thm:spr-consistency} and a consequence for the limiting sampling allocation are given in Appendix~\ref{app:spr-consistency}. SPR's stochastic sampling provides persistent exploration while favoring pairs with larger current risk. Under the bounded-temperature condition, every pair has $\pi_t(i,j)\ge e^{-\bar c}/|\mathcal Q|$, which is the exploration mechanism supporting Theorem~\ref{thm:spr-consistency}. 
Deterministic greedy acquisition does not ensure this coverage automatically. For example, AKG~\citep{Chen2016} selects a pair maximizing an approximation to the expected one-step improvement in ranking accuracy. 
Without an exploration component, such greedy maximization can repeatedly favor the same pair and leave other ranking-relevant comparisons insufficiently observed, as 
\pang{illustrated} in Section~\ref{sec:experiments}. 

\begin{remark}[Limiting Sampling Allocation]
\label{rem:spr-uniform}
Under the assumptions of Theorem~\ref{thm:spr-consistency}, if sampling continues indefinitely, then for every $(i,j)\in\mathcal Q$,
\[
\pi_t(i,j)\xrightarrow{\mathrm{a.s.}}\frac1{|\mathcal Q|},
\qquad
\frac1t\sum_{s=1}^t\ind\{(i_s,j_s)=(i,j)\}
\xrightarrow{\mathrm{a.s.}}\frac1{|\mathcal Q|}.
\]
As pairwise risks vanish, a bounded inverse temperature makes the softmax distribution approach the uniform distribution (Appendix~\ref{app:spr-consistency}). SPR concentrates comparisons while the ranking remains uncertain. In practice, sampling can stop once the evidence supports the report at the desired credibility level.
\end{remark}

\section{Budget Forecasting}
\label{sec:planning}

The credible stopping rule determines when the evidence supports a ranking at the desired accuracy. Planning for model calls and human annotation requires an earlier decision about how many additional comparisons to fund. Even at the same current credibility, two sampling policies can differ substantially in the time they take to resolve the remaining uncertainty. We therefore forecast the budget under the chosen sampling policy.

Given the current data $\cD_t$ and ranking target $\mathbf k$, fix a continuation policy $\pi$, an error tolerance $\epsilon\in[0,1)$, and a credibility threshold $1-\delta$ with $\delta\in(0,1)$. The number of additional comparisons required by Algorithm~\ref{alg:credible-stopping} is the first passage time
\[
T_\pi:=\inf\{n\in\mathbb N_0:\Gamma_{t+n,\epsilon}\ge1-\delta\}.
\]
Thus $T_\pi=0$ if the current report already meets the threshold. Otherwise, both the report and its credibility may change with each new comparison.

To simulate a posterior predictive continuation, we draw $\boldsymbol{\theta}\sim p(\cdot\mid\cD_t)$ once and hold it fixed throughout the continuation. At each step, we select a pair under $\pi$, generate a BTL outcome given $\boldsymbol{\theta}$, and update the posterior as in Algorithm~\ref{alg:credible-stopping}, lines~\ref{line:loop_start}--\ref{line:loop_end}. Independent repetitions capture uncertainty in the latent qualities as well as variation in future queries and responses.

We assume $\Prob(T_\pi<\infty\mid\cD_t)=1$. SPR satisfies this condition under Theorem~\ref{thm:spr-consistency}. The posterior has a density, so Assumption~\ref{ass:spr-cut-point} holds for almost every draw of $\boldsymbol{\theta}$. For each such draw, applying the theorem with $\cD_t$ as the initial data gives $\Gamma_{t+n,0}\to1$ almost surely. Since $\Gamma_{t+n,\epsilon}\ge\Gamma_{t+n,0}$, the threshold is reached in finite time almost surely under the posterior predictive law.

We choose the budget to limit the probability of an overrun to a prespecified level $\eta$. The following certificate uses an order statistic of the simulated stopping times to account for the finite number of simulations.

\begin{theorem}[Budget Certificate]
\label{thm:planning}
Fix $\eta\in(0,1)$ and a positive integer $K$ with $(K+1)\eta\ge1$.
Conditional on $\cD_t$, draw $K$ calibration continuations and one future continuation independently from the same posterior predictive law.
Let $T_{(1)}\le\cdots\le T_{(K)}$ be the ordered calibration stopping times and $T_\pi$ the future stopping time. Set
\begin{equation}
r=\lceil(K+1)(1-\eta)\rceil,\qquad
\widehat n_{\mathrm{cert}}=T_{(r)}.
\label{eq:planning-certified-budget}
\end{equation}
The budget is almost surely finite. The following probabilities average over the calibration simulations and the independent future continuation.

\emph{(i) Budget coverage.}
\begin{equation}
\Prob(T_\pi\le\widehat n_{\mathrm{cert}}\mid\cD_t)\ge1-\eta.
\label{eq:planning-coverage}
\end{equation}
\emph{(ii) Joint budget and accuracy guarantee.} Under exact Bayesian updating and exact credibility evaluation,
\begin{equation}
\Prob\!\left\{T_\pi\le\widehat n_{\mathrm{cert}},\;
d_{\mathbf k}(\widehat\cS_{\mathbf k,t+T_\pi},\cS_{\mathbf k}(\boldsymbol{\theta}))\le\epsilon
\,\middle|\,\cD_t\right\}\ge (1-\delta)(1-\eta).
\label{eq:planning-certificate}
\end{equation}
\end{theorem}

The proof is in Appendix~\ref{app:planning-proof}. Conditional on $\cD_t$, the $K$ calibration times and the future stopping time are exchangeable. After random tie-breaking, the future stopping time is equally likely to occupy any of the $K+1$ ranks. Each of the first $r$ ranks guarantees completion within the budget, which explains the factor $K+1$ in~\eqref{eq:planning-certified-budget}.

The two guarantees address distinct sources of error. By~\eqref{eq:planning-coverage}, the probability of exceeding the budget is at most $\eta$. Under exact inference, the report at the first crossing has posterior probability at least $1-\delta$ of meeting the accuracy tolerance. Averaging over histories that reach the threshold within budget gives the joint bound in~\eqref{eq:planning-certificate}, even when the time to completion depends on the difficulty of the ranking. For $\epsilon=0$, this bound applies to exact recovery within budget.

\section{Experiments}
\label{sec:experiments}

\subsection{Comparison of Sampling Policies across Ranking Targets}
\label{sec:results}

We compare SPR ($c_t\equiv c=30$) with other sampling policies across three ranking targets. We use simulated BTL responses with known latent qualities in Section~\ref{sec:simulation} and recorded human preferences from Chatbot Arena in Section~\ref{sec:real-arena}.
For each target, all policies share the same budget, prior, posterior update, and reporting rule. We use the Gaussian Laplace approximation in Section~\ref{sec:posterior-approximation} and 4096 scrambled Sobol integration points~\citep{Sobol1967}, with full-ranking reports and risks computed analytically using Proposition~\ref{prop:gaussian-bayes-report}.

\paragraph*{Comparison Policies}
We match each baseline to its intended ranking target, as shown in Table~\ref{tab:baselines}. 
Implementation details are given in Appendix~\ref{app:baseline-implementation}.

\begin{table}[H]
\centering
\caption{Comparison policies inclusion by ranking target.}
\label{tab:baselines}
\small
\setlength{\tabcolsep}{4pt}
\begin{tabularx}{\linewidth}{@{}>{\raggedright\arraybackslash}X>{\raggedright\arraybackslash}p{0.28\linewidth}ccc@{}}
\toprule
Policy & Reference & \shortstack{Top-$k$\\identification} & \shortstack{Top-$k$\\ranking} & \shortstack{Full\\ranking}\\
\midrule
Uniform & --- & Yes & Yes & Yes\\
Active Ranking (AR) & \citet{Heckel2019} & Yes & Yes & Yes\\
Hamming-LUCB ($h=0$) & \citet{Heckel2018} & Yes & --- & ---\\
Top-$k$-aware & \citet{Xu2026} & Yes & --- & ---\\
Tournament-and-heap (TOP) & \citet{Mohajer2017} & Yes & Yes & ---\\
Approximate knowledge gradient (AKG) & \citet{Chen2016} & --- & --- & Yes\\
Repeated Quicksort & \citet{Maystre2017} & --- & --- & Yes\\
Bayes-Entropy & \citet{Maystre2017} & --- & --- & Yes\\
D-optimal & \citet{Liu2026} & --- & --- & Yes\\
\bottomrule
\end{tabularx}
\end{table}

\paragraph*{Evaluation Metrics}
Let $\cS^{\mathrm{ref}}\in\mathcal A_{\mathbf k}$ denote the ordered partition used to evaluate recovery: it is $\cS_{\mathbf k}(\boldsymbol{\theta}^\star)$ in the simulations and the reference ranking fitted to the full filtered dataset in the real-data experiments. For a budget of $N$ new comparisons, we report
\begin{align}
\text{Average ranking risk}
&=\frac1N\sum_{t=1}^{N}R_{t-1},\label{eq:metric-risk}\\
\text{Terminal ranking credibility}
&=\Gamma_{N,0},\label{eq:metric-credibility}\\
\text{Terminal exact recovery}
&=\ind\{\widehat\cS_{\mathbf k,N}=\cS^{\mathrm{ref}}\}.
\label{eq:metric-recovery}
\end{align}
Average ranking risk measures the report's posterior expected Kemeny distance throughout sampling. It captures the quality of intermediate leaderboards, which matters when rankings are reported as comparisons arrive. Credibility measures posterior support for the entire reported partition and provides a basis for deciding whether more comparisons are needed. Together, these metrics describe both the expected magnitude of ranking error and the posterior probability that the report is correct. 

\subsubsection{Simulation}
\label{sec:simulation}

We consider $M=10$ models and three ranking targets: top-3 identification with $\mathbf k=(0,3,10)$, top-3 ranking with $\mathbf k=(0,1,2,3,10)$, and full ranking with $\mathbf k=(0,1,\ldots,10)$. 
We assume the prior distribution $p(\boldsymbol{\theta}) = \mathcal N(0,I_{10})$ and start with $\cD_0=\varnothing$. In each replicate, $\boldsymbol{\theta}^\star$ is drawn from the prior and comparisons are generated by $Y_t\mid i_t,j_t\sim\Bern\{\sigma(\theta^\star_{i_t}-\theta^\star_{j_t})\}$ for all methods and ranking targets.
Because we draw $\boldsymbol{\theta}^\star$ from the prior, mean credibility $\Gamma_{t,0}$ under exact Bayesian inference equals the probability of exact recovery.
Performance is evaluated over 1000 paired replicates. Supplementary experiments in Appendix~\ref{app:supplementary-experiments} examine the effects of $c_t$, $\cD_0$, and $\boldsymbol{\theta}^\star$.

\begin{figure}[H]
\centering
\includegraphics[width=\linewidth]{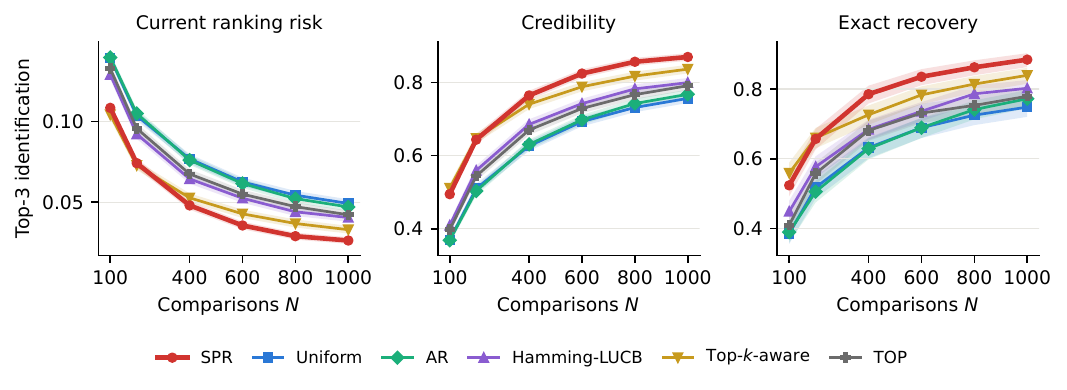}
\caption{Cold start with prior-predictive qualities: Top-3 identification. Shading gives pointwise 95\% intervals.}
\label{fig:cold-prior-selection}
\end{figure}

\begin{figure}[H]
\centering
\includegraphics[width=\linewidth]{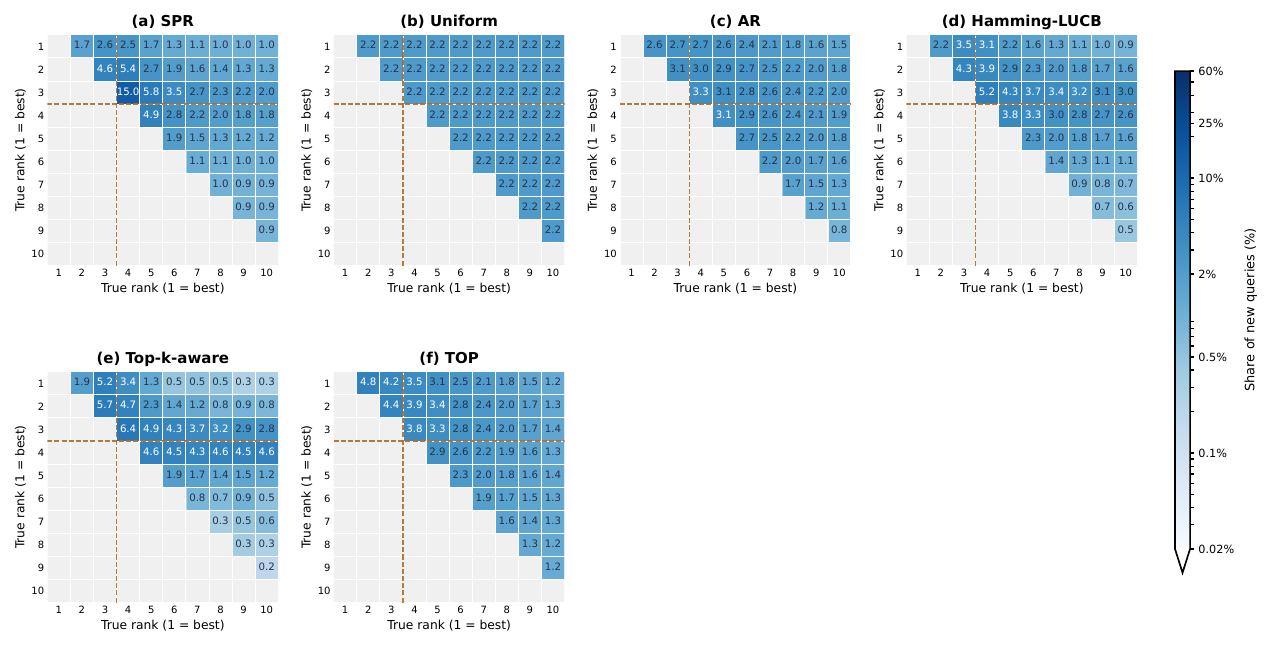}
\caption{Query allocation for Top-3 identification. Models are aligned by true quality rank.}
\label{fig:query-allocation-top3_selection}
\vspace{-1em}
\end{figure}

\begin{figure}[H]
\centering
\includegraphics[width=\linewidth]{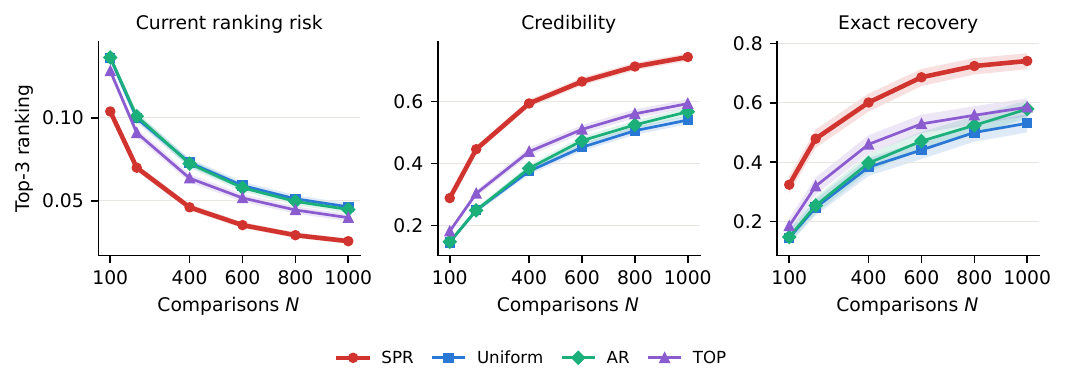}
\caption{Cold start with prior-predictive qualities: Top-3 ranking. Shading gives pointwise 95\% intervals.}
\label{fig:cold-prior-ordered}
\end{figure}

\begin{figure}[H]
\centering
\includegraphics[width=\linewidth]{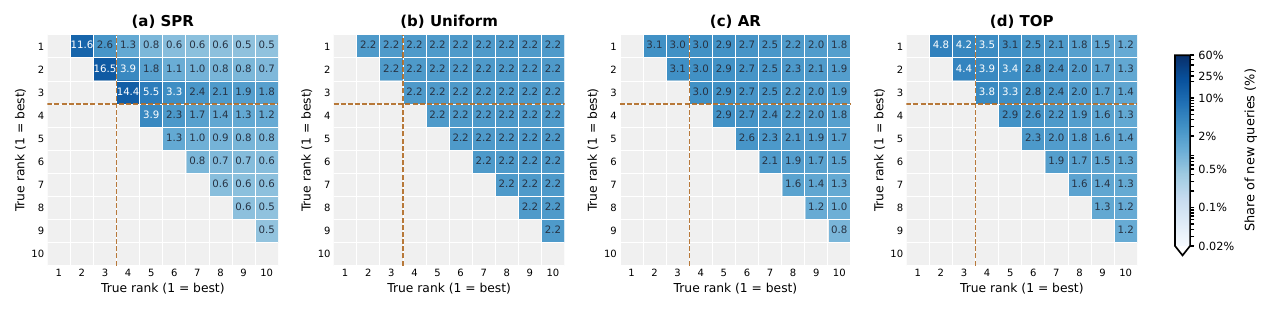}
\caption{Query allocation for cold-start prior-predictive Top-3 ranking. Models are aligned by true quality rank.}
\label{fig:query-allocation-ordered_top3}
\end{figure}

Tables~\ref{tab:topk-results}-\ref{tab:full-results} report replicate means at the specified budgets, with 95\% confidence intervals in Appendix~\ref{app:supplementary-experiments}. SPR has the lowest average ranking risk and the highest terminal credibility and recovery for all three ranking targets.
Figures~\ref{fig:cold-prior-selection}, \ref{fig:cold-prior-ordered}, and~\ref{fig:cold-prior-full} show the current risk $R_t$, credibility $\Gamma_{t,0}$, and recovery at selected comparison budgets $t$, with nominal pointwise 95\% intervals. 
To relate these trajectories to the choice of comparisons, we align the models in each replicate by their true ranks and record the fraction of queries assigned to each pair. Each cell in Figures~\ref{fig:query-allocation-top3_selection}, \ref{fig:query-allocation-ordered_top3}, and~\ref{fig:query-allocation-full_ranking} averages this fraction over replicates. The policies observe only the comparison history. Concentration near a particular rank indicates how well a policy locates that part of the ordering from the votes. We also measure the time to select the next pair once the posterior and policy state are available. We average over the first 1000 queries in the same 20 replicates for all policies (Appendix~\ref{app:supplementary-experiments}).

\paragraph*{Top-3 Identification}
For identification, all six permutations of the three leading models give the same report. Once two models are sufficiently likely to belong to the top three, even considerable uncertainty about their relative order contributes little to the ranking risk. The remaining comparisons are most useful when they help determine which models qualify for the set. SPR and Top-$k$-aware perform similarly early in sampling (Figure~\ref{fig:cold-prior-selection}). As evidence accumulates, SPR attains higher credibility and recovers the correct set more frequently. At 1000 comparisons, the difference in recovery is 4.5 percentage points over Top-$k$-aware, the strongest baseline on all three metrics (Table~\ref{tab:topk-results}). In simulation, SPR also takes about 63\% less time to select a pair compared with Top-$k$-aware.

\begin{table}[H]
\centering
\caption{Cold-start prior-predictive Top-3 identification at 1000 new comparisons.}
\label{tab:topk-results}
\small
\setlength{\tabcolsep}{5pt}
\begin{tabular}{@{}lccc@{}}
\toprule
Policy & Average risk $\downarrow$ & Credibility (\%) $\uparrow$ & Exact recovery (\%) $\uparrow$\\
\midrule
SPR & $\mathbf{0.0576}$ & $\mathbf{86.9}$ & $\mathbf{88.4}$\\
Uniform & $0.0851$ & $75.6$ & $74.8$\\
AR & $0.0842$ & $76.7$ & $77.2$\\
Hamming-LUCB & $0.0745$ & $79.9$ & $80.2$\\
Top-$k$-aware & $0.0617$ & $83.6$ & $83.9$\\
TOP & $0.0785$ & $79.1$ & $77.9$\\
\bottomrule
\end{tabular}
\end{table}

The difference in query allocation is clearer in Figure~\ref{fig:query-allocation-top3_selection}. SPR concentrates comparisons on the pair straddling the cutoff at ranks $(3,4)$. Hamming-LUCB and Top-$k$-aware also emphasize models near the cutoff, but compare them with a wider range of opponents. A direct comparison of the two closest contenders supplies evidence about the quality difference that determines membership when the other positions are settled.

\paragraph*{Top-3 Ranking}
With the same comparison budget, we now require the correct order of the three selected models. Swapping the first two models preserves the selected set but prevents exact recovery of the ordered list. Before the halfway point, SPR's recovery rate already exceeds the 58.5\% that TOP achieves with all 1,000 comparisons (Figure~\ref{fig:cold-prior-ordered} and Table~\ref{tab:ordered-topk-results}). SPR also has the lowest average risk, so its advantage extends to the severity of ranking errors over the course of sampling.


\begin{table}[H]
\centering
\caption{Cold-start prior-predictive Top-3 ranking at 1000 new comparisons.}
\label{tab:ordered-topk-results}
\small
\setlength{\tabcolsep}{5pt}
\begin{tabular}{@{}lccc@{}}
\toprule
Policy & Average risk $\downarrow$ & Credibility (\%) $\uparrow$ & Exact recovery (\%) $\uparrow$\\
\midrule
SPR & $\mathbf{0.0563}$ & $\mathbf{74.4}$ & $\mathbf{74.1}$\\
Uniform & $0.0822$ & $54.1$ & $53.1$\\
AR & $0.0813$ & $56.7$ & $57.9$\\
TOP & $0.0755$ & $59.3$ & $58.5$\\
\bottomrule
\end{tabular}
\end{table}

Figure~\ref{fig:query-allocation-ordered_top3} shows how the allocation responds to this change in ranking target. The concentration at ranks $(3,4)$ persists, and two additional pairs, $(1,2)$ and $(2,3)$, now receive substantial attention. These three pairs correspond to the three cut points of the ordered partition. SPR can shift comparisons among them as the evidence about each gap changes. AR and TOP distribute their queries more broadly, with more of the budget spent on comparisons away from these cut points.

\begin{samepage}
\paragraph*{Full Ranking}
For a full ranking, a single adjacent reversal contributes only $1/45$ to the normalized Kemeny distance, yet it suffices to invalidate the entire order. Consequently, small differences in risk can accompany substantial differences in exact recovery. With fewer than 5,000 comparisons, SPR recovers the full order more often than the best baseline D-optimal sampling does with 10,000 comparisons (Figure~\ref{fig:cold-prior-full} and Table~\ref{tab:full-results}).

\par
\end{samepage}

\begin{table}[H]
\centering
\caption{Cold-start prior-predictive Full ranking at 10000 new comparisons.}
\label{tab:full-results}
\small
\setlength{\tabcolsep}{5pt}
\begin{tabular}{@{}lccc@{}}
\toprule
Policy & Average risk $\downarrow$ & Credibility (\%) $\uparrow$ & Exact recovery (\%) $\uparrow$\\
\midrule
SPR & $\mathbf{0.0203}$ & $\mathbf{71.8}$ & $\mathbf{71.1}$\\
Uniform & $0.0296$ & $50.5$ & $50.4$\\
AR & $0.0291$ & $51.9$ & $52.5$\\
AKG & $0.1006$ & $4.5$ & $4.2$\\
Quicksort & $0.0292$ & $51.1$ & $51.1$\\
Bayes-Entropy & $0.0267$ & $54.6$ & $53.0$\\
D-optimal & $0.0267$ & $54.5$ & $54.6$\\
\bottomrule
\end{tabular}
\end{table}

\begingroup
\setlength{\intextsep}{8pt}
\setlength{\abovecaptionskip}{5pt}
\begin{figure}[H]
\centering
\includegraphics[width=\linewidth,trim={0 8bp 0 5bp},clip]{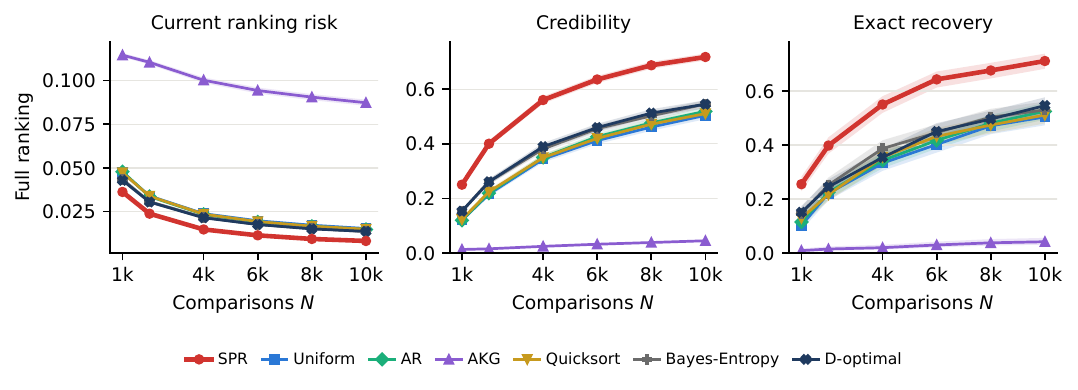}
\caption{Cold start with prior-predictive qualities: Full ranking. Shading gives pointwise 95\% intervals.}
\label{fig:cold-prior-full}
\end{figure}

In Figure~\ref{fig:query-allocation-full_ranking}, SPR allocates about 29\% of comparisons to pairs at ranks $(4,5)$, $(5,6)$, and $(6,7)$, compared with about 9\% for each of Bayes-Entropy and D-optimal sampling. Under the i.i.d. Gaussian prior, adjacent qualities tend to be closer near the center of the ranking. At comparable posterior precision, these pairs may remain harder to order. 
SPR's emphasis on uncertain pairwise orders is consistent with its lower average ranking risk and higher exact recovery rate in Table~\ref{tab:full-results}. On average, SPR selects the next pair in less than one fifth of the time required by either Bayes-Entropy or D-optimal sampling (Table~\ref{tab:complete-cold-prior-full_ranking}).

\begin{figure}[H]
\centering
\includegraphics[width=\linewidth,trim={0 5bp 0 5bp},clip]{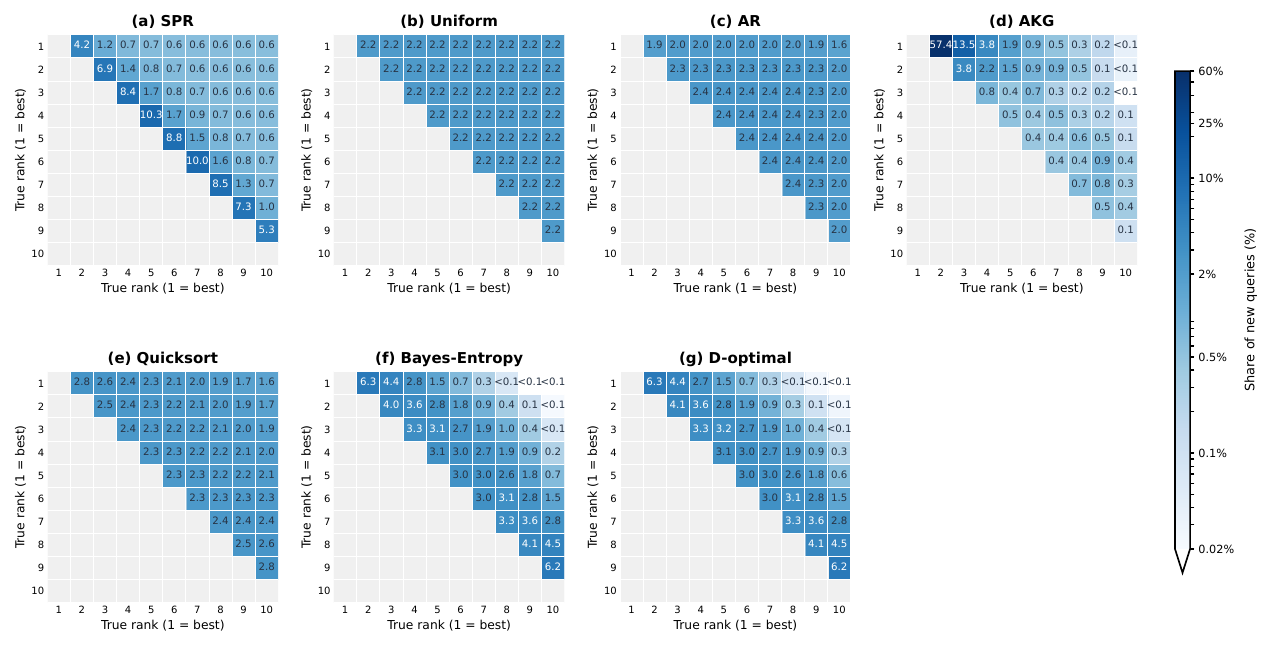}
\caption{Query allocation for cold-start prior-predictive Full ranking. Models are aligned by true quality rank.}
\label{fig:query-allocation-full_ranking}
\end{figure}
\endgroup

\subsubsection{LLM Evaluation with Chatbot Arena Data}
\label{sec:real-arena}

\paragraph*{Data and Reference Ranking}
We study the three ranking targets in Section~\ref{sec:simulation} using public human preference data from Chatbot Arena~\citep{Chiang2024,ArenaData2025}. We select $M=10$ models with at least 100 recorded votes for every pair excluding ties. Let $\widehat{\boldsymbol{\theta}}$ denote the BTL maximum-likelihood estimate fitted to all 7,421 comparisons among the selected models, normalized so that $\sum_{i=1}^{M}\widehat\theta_i=0$ (Appendix~\ref{app:real-arena}). For each target, the evaluation reference is $\cS^{\mathrm{ref}}=\cS_{\mathbf k}(\widehat{\boldsymbol{\theta}})$. This reference is used only to evaluate recovery and is unavailable to the sampling policies.

\paragraph*{Sampling Protocol}
Each run starts with $\cD_0=\varnothing$ and prior $\boldsymbol{\theta}\sim\mathcal N(0,I_M)$, and continues to $N=6000$ new comparisons.
Querying a pair returns a judgment sampled with replacement from that pair's recorded outcomes.

For each target, we compare the applicable policies in Table~\ref{tab:baselines} over 1000 paired replicates, using common random streams across policies. Table~\ref{tab:arena10-ci} summarizes performance across the three ranking targets. SPR achieved lower average ranking risk and higher terminal credibility and exact recovery than every baseline for each target. All 42 differences were statistically significant after Holm adjustment ($p_{\mathrm{adj}}<0.01$). We used two-sided paired $t$-tests for risk and credibility and two-sided exact McNemar tests for recovery, pairing runs by replicate. These comparisons quantify variation under repeated sampling from the recorded votes for this ten-model panel.

\begin{table}[H]
\centering
\caption{Chatbot Arena results after 6000 comparisons. Entries are means over 1000 paired replicates with pointwise 95\% confidence intervals in brackets. We use Student-$t$ intervals for average ranking risk and terminal credibility and Wilson score intervals~\citep{Wilson1927} for exact recovery. Bold indicates the best mean for each target and metric.}
\label{tab:arena10-ci}
\small
\setlength{\tabcolsep}{3pt}
\begin{tabular}{@{}lccc@{}}
\toprule
Policy & Average risk & Credibility (\%) & Exact recovery (\%)\\
\midrule
\multicolumn{4}{l}{\emph{Top-3 identification}}\\
SPR & \textbf{0.0381 [0.0369, 0.0393]} & \textbf{93.6 [93.1, 94.2]} & \textbf{97.9 [96.8, 98.6]}\\
Uniform & 0.0694 [0.0679, 0.0708] & 80.5 [79.5, 81.5] & 85.4 [83.1, 87.5]\\
AR & 0.0600 [0.0586, 0.0613] & 87.6 [86.7, 88.4] & 94.5 [92.9, 95.8]\\
Hamming-LUCB & 0.0508 [0.0495, 0.0521] & 90.3 [89.6, 91.1] & 95.6 [94.1, 96.7]\\
Top-$k$-aware & 0.0469 [0.0455, 0.0484] & 89.5 [88.7, 90.3] & 95.2 [93.7, 96.4]\\
TOP & 0.0615 [0.0600, 0.0629] & 84.3 [83.3, 85.2] & 91.5 [89.6, 93.1]\\
\midrule
\multicolumn{4}{l}{\emph{Top-3 ranking}}\\
SPR & \textbf{0.0353 [0.0343, 0.0362]} & \textbf{90.4 [89.7, 91.1]} & \textbf{98.0 [96.9, 98.7]}\\
Uniform & 0.0610 [0.0598, 0.0621] & 73.9 [72.9, 74.9] & 84.8 [82.4, 86.9]\\
AR & 0.0548 [0.0537, 0.0559] & 84.1 [83.2, 85.0] & 92.8 [91.0, 94.2]\\
TOP & 0.0538 [0.0526, 0.0549] & 82.1 [81.2, 83.0] & 90.2 [88.2, 91.9]\\
\midrule
\multicolumn{4}{l}{\emph{Full ranking}}\\
SPR & \textbf{0.0356 [0.0351, 0.0360]} & \textbf{54.2 [53.1, 55.2]} & \textbf{73.7 [70.9, 76.3]}\\
Uniform & 0.0543 [0.0539, 0.0548] & 31.5 [30.8, 32.1] & 46.1 [43.0, 49.2]\\
AR & 0.0543 [0.0539, 0.0548] & 31.8 [31.1, 32.5] & 50.1 [47.0, 53.2]\\
AKG & 0.1268 [0.1255, 0.1280] & 1.3 [1.2, 1.4] & 0.2 [0.1, 0.7]\\
Quicksort & 0.0541 [0.0537, 0.0546] & 30.8 [30.1, 31.4] & 50.7 [47.6, 53.8]\\
Bayes-Entropy & 0.0479 [0.0474, 0.0483] & 34.6 [33.9, 35.4] & 48.8 [45.7, 51.9]\\
D-optimal & 0.0478 [0.0474, 0.0483] & 34.9 [34.2, 35.6] & 48.1 [45.0, 51.2]\\
\bottomrule
\end{tabular}
\end{table}

Holding the ten models and the budget fixed across targets lets us relate changes in recovery to the distinctions each target requires. Table~\ref{tab:arena10-theta} gives two complementary measures of difficulty. The fitted quality gaps summarize evidence from the entire comparison network, while the head-to-head proportions describe the votes available when a policy queries a particular pair.

\paragraph*{Top-3 Identification}
The fitted gap between the third and fourth models is about half the gap between the second and third. In their direct comparisons, the third model receives only 51.5\% of the votes. Thus, the pair that determines inclusion in the reference set also yields nearly balanced outcomes, and evidence from comparisons with common opponents can help distinguish the two contenders.

Several policies identify the reference set in over 95\% of replicates. At this level of recovery, average risk helps distinguish policies that achieve similar final results. Among the baselines, Hamming-LUCB has the highest terminal credibility and recovery, while Top-$k$-aware has the lowest average risk. SPR improved recovery over Hamming-LUCB by 2.3 percentage points ($p_{\mathrm{adj}}=0.0052$) and reduced average risk by 18.8\% relative to Top-$k$-aware. The reduction reflects the uncertainty associated with reports throughout the experiment, including those issued before the final comparison.

\paragraph*{Top-3 Ranking}
Requiring the correct order within the selected set has little effect on the recovery rate of SPR on this panel. The two gaps within the top three are larger than the gap at the cutoff, and the head-to-head votes favor the higher-ranked model more clearly for both pairs. The additional ordering requirements are therefore relatively easy to resolve here. In the prior-predictive simulations, either of the two leading gaps can be arbitrarily small across replicates, and the decline in recovery from identification to ranking is more pronounced.

TOP and AR show a larger drop in recovery. Both recover the ordered list less frequently than the unordered set. SPR maintains a recovery rate near 98\% and improves on AR, the closest baseline for recovery, by 5.2 percentage points. Its lower average risk and higher terminal credibility indicate that the reported order also receives stronger posterior support.

\paragraph*{Full Ranking}
Extending the report to all ten models brings several closely spaced competitors into the ranking. Each of the three successive gaps from ranks four through seven is smaller than the gap at the top-3 cutoff. All three distinctions must now be resolved within the same budget. This is where the choice of comparisons has the largest effect on recovery in the Arena experiment. SPR recovers the full reference order in 73.7\% of replicates, 23 percentage points more often than Quicksort, the strongest baseline for recovery.

The strongest baseline depends on the metric. D-optimal sampling and Bayes-Entropy attain lower average risk and higher terminal credibility than Quicksort, although Quicksort matches the reference order more often. SPR achieves the best result under each criterion.

Across all three targets, the recovery rate of SPR exceeds its mean terminal credibility, with the largest difference for full ranking. The two measures answer different questions. Recovery measures how often resampling the votes reproduces the reference ranking fitted to all recorded comparisons. Credibility measures the posterior probability of the reported ranking given the votes obtained in one run. Several nearby orders can retain appreciable posterior probability even when repeated samples frequently yield the same report. The prior-predictive identity between mean credibility and recovery in Section~\ref{sec:simulation} relies on averaging over latent qualities drawn from the prior, whereas the Arena panel remains fixed.

\subsection{Robustness of SPR}
\label{sec:spr-robustness}

\subsubsection{Experimental Design}
We examine how the performance of SPR varies with the inverse temperature, the availability of historical comparisons, and the distribution of latent qualities. For each of the three ranking targets in Section~\ref{sec:simulation}, we cross two initial-data regimes with two specifications of the true qualities. We keep the BTL response model and the $\mathcal N(0,I_{10})$ prior used for inference fixed throughout.

In the prior-predictive setting, we draw the ten true qualities independently from $N(0,1)$. In the fixed-grid setting, we randomly assign the values $\theta^\star_{(r)}=0.3(5.5-r)$, $r=1,\ldots,10$, to the models. The grid removes variation in adjacent gaps and lets us assess recovery when the distribution of true qualities differs from the prior. Cold starts use only the prior. Warm starts update it with ten independent judgments per pair, for a total of 450 initial comparisons.

Within each setting, we evaluate constant inverse temperatures $c\in\{10,20,30,40\}$ on 1000 paired replicates, sharing the true qualities, initial data, and sampling random stream across values of $c$. We measure exact recovery after 1000 new comparisons for every target. For comparison, the prior-predictive full-ranking tables use 10000 new comparisons in Appendix~\ref{app:supplementary-experiments}.

\subsubsection{Results}
\begin{figure}[H]
\centering
\includegraphics[width=\linewidth]{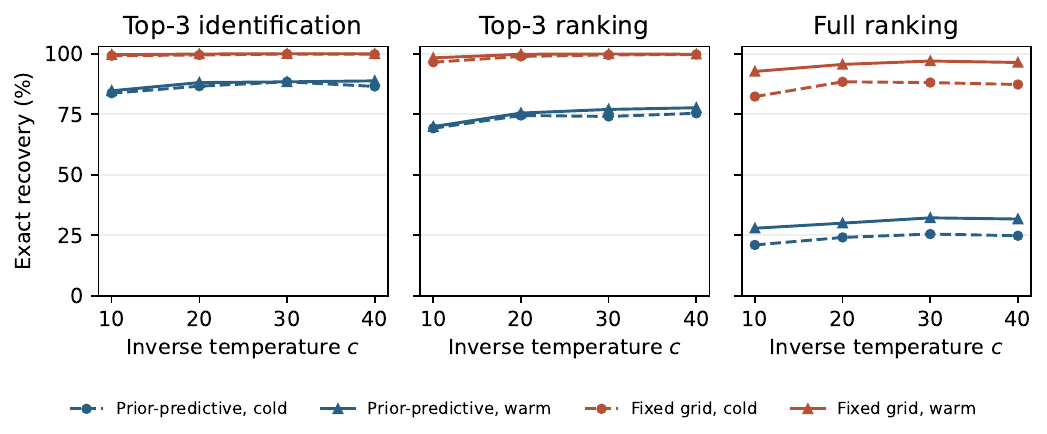}
\caption{Exact recovery after 1000 new comparisons. Color indicates the distribution of true qualities, and line style distinguishes warm and cold starts.}
\label{fig:spr-robustness}
\end{figure}

Figure~\ref{fig:spr-robustness} shows that recovery varies more across the two quality distributions than across the four values of $c$, particularly for full ranking.

\paragraph*{Sensitivity to the inverse temperature}
Exact recovery was relatively insensitive to $c$ over the range $20$--$40$. Within each of the 12 settings, recovery rates at $c=20,30,40$ differed by at most 2.2 percentage points. The lower value $c=10$ generally yielded lower recovery, consistent with the more diffuse sampling distribution in~\eqref{eq:policy}. 

\paragraph*{Initial comparisons}
Historical comparisons enter the framework through the initial posterior $p(\boldsymbol{\theta}\mid\cD_0)$. SPR uses this posterior to compute pairwise risks for the first adaptive query, so incorporating existing judgments requires no change to the sampling rule. With the same budget of 1000 new comparisons, warm-start recovery matched or exceeded cold-start recovery for every target, quality distribution, and value of $c$ tested. SPR outperformed passive sampling with the same historical comparisons.

\paragraph*{Spacing of model qualities}
Under prior-predictive sampling, two models near a cut point can have nearly equal qualities, making their order difficult to resolve within a fixed budget. The grid fixes every adjacent gap at 0.3, eliminating such near ties. This helps explain the higher recovery rates on the grid, particularly for full ranking, where a single reversal precludes exact recovery.

The grid also tests robustness to prior misspecification. Inference still uses an independent Gaussian prior, although the true qualities are a random permutation of ten fixed values. The BTL response model remains correctly specified. Across all three targets, both initial-data regimes, and all four values of $c$, SPR achieved higher exact recovery than Uniform on the grid. For cold-start full ranking, even the lowest recovery rate across the four SPR settings was 82.3\%, compared with 42.9\% for Uniform (Appendix~\ref{app:supplementary-experiments}).

\subsection{Budget Forecasting for Credible Stopping}
\label{sec:forecast-experiment}

\subsubsection{Experimental Design}
We forecast the additional comparisons needed for top-3 identification from a single warm start. We draw ten qualities independently from $N(0,1)$ and generate three BTL judgments per pair. All forecasts condition on these 135 judgments, which give the initial report an estimated credibility of 47.6\%.

In each of 1000 independent replicates, we draw 100 quality vectors independently from the initial Laplace posterior approximation, one per continuation. Each vector remains fixed along its path. We pair SPR ($c=30$) and Uniform using the same vectors and random numbers for generating responses. After each comparison, we update the Laplace approximation and estimate credibility with 4096 fixed Sobol points. With $\epsilon=0$, we record first crossings of nine credibility thresholds $1-\delta$ from 55\% to 95\% in increments of five percentage points.

For each policy and target, $K=99$ and $\eta=0.20$ give the 80th ordered calibration time as the certified budget~\eqref{eq:planning-certified-budget}. The remaining independent path validates all nine budgets. Completion is timely if the path reaches the target by its deadline. Joint success additionally requires that the reported set at first crossing match the top three under the validation path's quality vector.

We end each simulation once 80 calibration paths have reached 95\% credibility. By then, all nine deadlines are known and any unmet target on the validation path has missed its deadline. For each unobserved validation time, we use the next comparison as a lower bound and infinity as an upper bound. Both bounds gave the same median across all 1000 replicates for every policy and target.

\subsubsection{Results}
\begin{figure}[H]
\centering
\includegraphics[width=\linewidth]{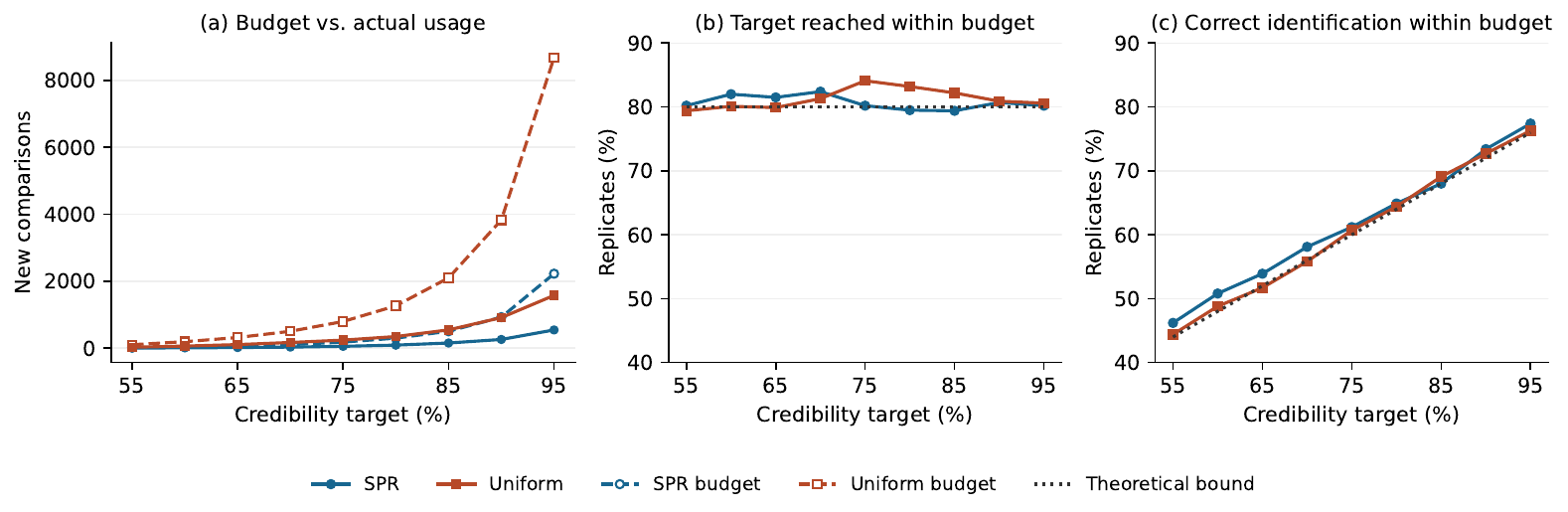}
\caption{Warm-start top-3 identification. Panel (a) compares median validation times (solid) and median certified budgets (dashed). Dotted lines mark the 80\% coverage bound in (b) and the exact-inference benchmark $0.80(1-\delta)$ for joint success in (c).}
\label{fig:budget-certificate-validation}
\end{figure}

Figure~\ref{fig:budget-certificate-validation} and Table~\ref{tab:budget-validation} compare the cost of reaching each target with the frequency of timely completion and correct identification within budget.

\paragraph*{Cost of increasing credibility}
Raising the credibility threshold $1-\delta$ reduces the posterior mass allowed on competing top-3 sets. For both policies, the median certified budget rose more steeply than the median validation time at high credibility levels (Figure~\ref{fig:budget-certificate-validation}(a)).
At $1-\delta=95\%$, the median certified budget exceeded the median validation time by 1679.5 comparisons for SPR and 7101.5 for Uniform. Relative to median usage, the budgets were 4.1 and 5.5 times as large, respectively. For this initial history, SPR thus required fewer comparisons on a typical path and a smaller reserve above typical usage at comparable coverage. 

\begin{table}[H]
\centering
\caption{Budget forecasts for top-3 identification. Both rates use all 1000 replicates per policy. The last column gives the joint lower bound under exact inference.}
\label{tab:budget-validation}
\small
\setlength{\tabcolsep}{4pt}
\begin{tabular}{@{}rrrrrrrr@{}}
\toprule
& \multicolumn{2}{c}{Median budget} & \multicolumn{2}{c}{On time (\%)} & \multicolumn{3}{c}{On time and correct (\%)}\\
\cmidrule(lr){2-3}\cmidrule(lr){4-5}\cmidrule(lr){6-8}
$1-\delta$ (\%) & SPR & Uniform & SPR & Uniform & SPR & Uniform & Bound\\
\midrule
55 & 19 & 105 & 80.2 & 79.4 & 46.2 & 44.4 & 44\\
60 & 35 & 194.5 & 82.0 & 80.1 & 50.8 & 48.8 & 48\\
65 & 62 & 319 & 81.5 & 79.9 & 53.9 & 51.7 & 52\\
70 & 107 & 505 & 82.4 & 81.3 & 58.1 & 55.8 & 56\\
75 & 182 & 797 & 80.2 & 84.1 & 61.2 & 60.7 & 60\\
80 & 300.5 & 1266 & 79.5 & 83.2 & 64.9 & 64.4 & 64\\
85 & 506 & 2099 & 79.4 & 82.2 & 68.0 & 69.1 & 68\\
90 & 926 & 3827.5 & 80.7 & 80.9 & 73.4 & 72.7 & 72\\
95 & 2224.5 & 8678 & 80.2 & 80.6 & 77.4 & 76.3 & 76\\
\bottomrule
\end{tabular}
\end{table}

\paragraph*{Budget coverage}
Conditional on the initial history, all 100 paths for each policy follow the same simulation and inference procedure. Their stopping times remain exchangeable under the numerical approximation, so the rank argument in Theorem~\ref{thm:planning}(i) applies at each fixed target. Coverage averages over both the calibration paths and the independent validation path. Both policies finished on time in about four out of five replicates (Figure~\ref{fig:budget-certificate-validation}(b)). The lowest observed rate was 79.4\%, within one Monte Carlo standard error of 80\% (about 1.3 percentage points for 1000 replicates).

\paragraph*{Joint budget and accuracy guarantee}
Under exact inference, the posterior probability of correct identification at the first crossing is at least $1-\delta$, giving the joint lower bound $0.80(1-\delta)$ in Theorem~\ref{thm:planning}(ii). For the Laplace and Sobol implementation, this bound serves as a benchmark. At $1-\delta=95\%$, joint success reached 77.4\% for SPR and 76.3\% for Uniform, close to the 76\% benchmark (Figure~\ref{fig:budget-certificate-validation}(c)). Across targets, the increase in joint success primarily reflected greater accuracy among timely reports, while completion rates remained near 80\%.







\bibliographystyle{plainnat}
\bibliography{bayesian_active_ranking_references}

\clearpage
\pdfbookmark[1]{Supplementary Material}{spr-supplement}
\begin{center}
  {\large\bfseries
   Supplementary Material to\\
   ``Bayesian Active Ranking from Pairwise Comparisons:\\
   A Unified Framework for LLM Leaderboards''}\par
\end{center}

\noindent
Appendix~\ref{app:baseline-implementation} describes how we implemented SPR and the comparison policies. Appendix~\ref{app:supplementary-experiments} reports additional simulation results for cold and warm starts under both the prior-predictive and fixed-grid settings. Appendix~\ref{app:real-arena} gives the Bradley--Terry estimates and summarizes the recorded votes for the ten Chatbot Arena models. Appendix~\ref{app:proofs} gives the proofs of Proposition~\ref{prop:gaussian-bayes-report} and Theorems~\ref{thm:spr-consistency} and~\ref{thm:planning}, along with the derivation of the limiting sampling allocation in Remark~\ref{rem:spr-uniform}.

\appendix
\numberwithin{equation}{section}
\setcounter{table}{0}
\renewcommand{\thetable}{S\arabic{table}}
\renewcommand{\theHtable}{supp.\arabic{table}}

\section{Implementation of Comparison Policies}
\label{app:baseline-implementation}

All policies use the same query-selection implementations in the simulation and real-data experiments, within the common posterior updating and reporting procedure in Section~\ref{sec:experiments}. Each step acquires one judgment, and repeated queries are allowed. We run every policy to the specified comparison budget, including policies originally designed to stop after identification. Initial comparisons enter the common posterior; their use in a policy's internal acquisition state is specified below.

\paragraph*{SPR}
SPR uses~\eqref{eq:policy} with a constant inverse temperature within each run. Its risks use the same 4096 Sobol integration points as the ranking report, with analytic full-ranking scores from Proposition~\ref{prop:gaussian-bayes-report}. Thus, acquisition and reporting use the same assessment of ranking error.

\paragraph*{Uniform}
Each query is sampled independently and uniformly from $\mathcal Q$.

\paragraph*{Active Ranking (AR)}
We use the prescribed cut points and the smaller confidence radius from Section~5.2 of \citet{Heckel2019}, with $\delta=0.05$:
\[
\alpha_t=\frac14\sqrt{\frac{\log\{(M/3)(\log t+1)/\delta\}}{t}}.
\]
Here $t$ is the per-model Borda observation count. Balanced initial records initialize both participating models' counts and wins. Subsequently, each active model is compared once per round with an opponent sampled uniformly from the other $M-1$ models; only the focal model's Borda statistic is updated. Assignments use the original $4\alpha_t$ separation threshold. We serialize the round's queries and switch to uniform sampling after all assignments are certified.

\paragraph*{Hamming-LUCB}
We set $h=0$ and $\delta=0.05$, using the confidence radius in Section~3.1 of \citet{Heckel2018}. Borda initialization and focal-model updates follow AR. Each round selects the model with the smallest lower confidence bound inside the estimated top $k$ and the largest upper confidence bound outside it, then compares each with a uniformly sampled opponent. The two queries are serialized, and sampling continues to the common budget after the native stopping condition is met.

\paragraph*{Top-$k$-Aware}
Following \citet{Xu2026}, we select the pair maximizing
\[
\widehat p_{ij}(1-\widehat p_{ij})
(\Sigma_{ii}+\Sigma_{jj}-2\Sigma_{ij})
\{H(p_i)+H(p_j)\},
\]
where $\widehat p_{ij}=\sigma(\mu_i-\mu_j)$, $p_i=\allowbreak\Prob_{\boldsymbol{\theta}\sim p(\cdot\mid\cD_t)}\{i\in S_1(\boldsymbol{\theta})\}$, and $H(p)=-p\log p-(1-p)\log(1-p)$. We set both judge-bias terms to zero and use the common Gaussian posterior in place of the original bias-aware posterior. Membership probabilities use 1024 scrambled Sobol integration points.
The three factors favor a close predicted contest, a poorly determined quality difference, and uncertain membership of one or both models. The entropy term gives the score its dependence on the selected value of $k$. We update after each judgment and break score ties by a fixed pair order.

\paragraph*{Tournament-and-Heap (TOP)}
We use SELECT and TOP of \citet{Mohajer2017}, with five fresh judgments per majority decision, balanced random groups, and tournament byes. Each pass extracts the requested $k$ models and restarts with fresh groups. Initial records enter the common posterior, while the tournament starts anew. An unfinished pass or majority decision is truncated at the budget; every acquired judgment is retained for reporting.

\paragraph*{Approximate Knowledge Gradient (AKG)}
For full ranking, we use the homogeneous-worker acquisition rule of \citet{Chen2016}. Its internal state starts from $\operatorname{Dirichlet}(1,\ldots,1)$ and replays initial comparisons through the original moment-matching updates. At each step it maximizes the expected one-step increase in ranking accuracy, with fixed pair-order tie-breaking. New judgments update this state, while reported rankings use the common Gaussian posterior.

\paragraph*{Repeated Quicksort}
Following \citet{Maystre2017}, we use random pivots and one fresh judgment per pivot comparison, restarting after each completed sorting pass. Initial data enter the common posterior without preordering the sort. A pass may be truncated at the budget. Reports use the common posterior rather than an aggregation of sorting outputs.

\paragraph*{Bayes-Entropy}
Bayes-Entropy maximizes expected information gain under the current Gaussian posterior~\citep{MacKay1992,Maystre2017}:
\[
H\!\left(\E_{\boldsymbol{\theta}\sim\mathcal N(\mu,\Sigma)}[\sigma(\theta_i-\theta_j)]\right)
-\E_{\boldsymbol{\theta}\sim\mathcal N(\mu,\Sigma)}\!\left[H\!\left(\sigma(\theta_i-\theta_j)\right)\right].
\]
The first term measures uncertainty in the next vote given the data. The second averages the uncertainty that would remain if the qualities were known. Their difference isolates the information the vote carries about the qualities.

We compute these expectations by 64-point Gauss--Hermite quadrature and sample uniformly among maximizing pairs. The common Laplace posterior replaces the original EP inference and is updated after each observed judgment. This policy is used for full ranking.

\paragraph*{D-Optimal}
Following \citet{Liu2026}, acquisition uses a separate unpenalized BTL maximum-likelihood estimate, with the last model's score fixed to zero. All initial and acquired labels enter this estimate. We sample uniformly until the directed win graph is strongly connected and a finite estimate exists. Thereafter we maximize
\[
\log\{1+w_{ij}d_{ij}^{\mathsf T}I_t^{-1}d_{ij}\},
\]
where $I_t$ is the $(M-1)$-dimensional Fisher information, $d_{ij}$ is the anchored comparison contrast, and $w_{ij}$ is the fitted Bernoulli variance. Numerical ties are broken uniformly. This policy is used for full ranking; reports continue to use the common posterior.

\section{Additional Simulation Results}
\label{app:supplementary-experiments}

Each table uses 1000 paired replicates. The prior-predictive full-ranking experiments use 10000 new comparisons in both initial-data regimes (Tables~\ref{tab:complete-cold-prior-full_ranking} and~\ref{tab:complete-warm-prior-full_ranking}). The other tables use 1000 new comparisons. Each table includes SPR at $c\in\{10,20,30,40\}$ and the baselines for its target. The SPR runs at different inverse temperatures use the same sampling random stream.

Warm starts add ten initial observations per pair from a separate random stream, giving $|\cD_0|=450$. Fixed-grid qualities have decreasingly ordered values $\theta^\star_{(r)}=0.3\{(M+1)/2-r\}$, assigned to randomly permuted model labels.

The tables report means and 95\% confidence intervals. We use Student-$t$ intervals for mean risk and credibility and Wilson score intervals~\citep{Wilson1927} for exact recovery. Bold marks the best mean in each performance column.

Average query time is mean wall-clock milliseconds per query over the first 1000 acquisition steps in a common set of 20 paired replicates. The timer starts with the current posterior and policy state available and ends when the query pair is returned. All timings use eight workers on the same machine.\\

\noindent\begin{minipage}{\linewidth}
\subsection{Cold Start with Prior-Predictive Qualities}
\label{app:cold-prior}

\subsubsection{Top-3 Identification}\leavevmode\par
\begingroup
\centering
\captionsetup{hypcap=false}\captionof{table}{Cold start with prior-predictive qualities. Top-3 identification at 1000 new comparisons.}
\label{tab:complete-cold-prior-top3_selection}
\footnotesize
\setlength{\tabcolsep}{3pt}
\begin{tabular}{@{}lcccc@{}}
\toprule
Policy & Avg. risk $\downarrow$ & Credibility (\%) $\uparrow$ & Recovery (\%) $\uparrow$ & Avg. query time (ms) $\downarrow$ \\
\midrule
SPR ($c=10$) & $0.0645\;[0.0626,0.0665]$ & $83.9\;[82.8,84.9]$ & $83.7\;[81.3,85.9]$ & 0.111\\
SPR ($c=20$) & $0.0590\;[0.0571,0.0609]$ & $86.0\;[85.0,87.0]$ & $86.6\;[84.3,88.6]$ & 0.112\\
SPR ($c=30$) & $\mathbf{0.0576}\;[0.0557,0.0595]$ & $\mathbf{86.9}\;[85.9,88.0]$ & $\mathbf{88.4}\;[86.3,90.2]$ & 0.117\\
SPR ($c=40$) & $0.0592\;[0.0571,0.0613]$ & $86.6\;[85.5,87.7]$ & $86.5\;[84.2,88.5]$ & 0.112\\
\midrule
Uniform & $0.0851\;[0.0830,0.0873]$ & $75.6\;[74.4,76.9]$ & $74.8\;[72.0,77.4]$ & 0.0174\\
AR & $0.0842\;[0.0820,0.0864]$ & $76.7\;[75.4,78.0]$ & $77.2\;[74.5,79.7]$ & 0.0273\\
Hamming-LUCB & $0.0745\;[0.0724,0.0767]$ & $79.9\;[78.7,81.2]$ & $80.2\;[77.6,82.6]$ & 0.0451\\
Top-$k$-aware & $0.0617\;[0.0597,0.0638]$ & $83.6\;[82.4,84.8]$ & $83.9\;[81.5,86.0]$ & 0.313\\
TOP & $0.0785\;[0.0764,0.0806]$ & $79.1\;[77.8,80.3]$ & $77.9\;[75.2,80.4]$ & 0.0177\\
\bottomrule
\end{tabular}
\par
\endgroup
\end{minipage}
\par\medskip

\noindent\begin{minipage}{\linewidth}
\subsubsection{Ranking within Top-3}\leavevmode\par
\begingroup
\centering
\captionsetup{hypcap=false}\captionof{table}{Cold start with prior-predictive qualities. Ranking within top-3 at 1000 new comparisons.}
\label{tab:complete-cold-prior-ordered_top3}
\footnotesize
\setlength{\tabcolsep}{3pt}
\begin{tabular}{@{}lcccc@{}}
\toprule
Policy & Avg. risk $\downarrow$ & Credibility (\%) $\uparrow$ & Recovery (\%) $\uparrow$ & Avg. query time (ms) $\downarrow$ \\
\midrule
SPR ($c=10$) & $0.0608\;[0.0592,0.0624]$ & $68.9\;[67.7,70.2]$ & $69.2\;[66.3,72.0]$ & 0.147\\
SPR ($c=20$) & $0.0565\;[0.0551,0.0580]$ & $73.5\;[72.3,74.7]$ & $74.5\;[71.7,77.1]$ & 0.146\\
SPR ($c=30$) & $\mathbf{0.0563}\;[0.0548,0.0577]$ & $\mathbf{74.4}\;[73.1,75.6]$ & $74.1\;[71.3,76.7]$ & 0.18\\
SPR ($c=40$) & $0.0584\;[0.0569,0.0600]$ & $74.3\;[73.1,75.6]$ & $\mathbf{75.4}\;[72.6,78.0]$ & 0.147\\
\midrule
Uniform & $0.0822\;[0.0803,0.0841]$ & $54.1\;[52.7,55.4]$ & $53.1\;[50.0,56.2]$ & 0.0268\\
AR & $0.0813\;[0.0793,0.0832]$ & $56.7\;[55.3,58.2]$ & $57.9\;[54.8,60.9]$ & 0.0394\\
TOP & $0.0755\;[0.0736,0.0774]$ & $59.3\;[57.9,60.8]$ & $58.5\;[55.4,61.5]$ & 0.0222\\
\bottomrule
\end{tabular}
\par
\endgroup
\end{minipage}
\par\medskip

\noindent\begin{minipage}{\linewidth}
\subsubsection{Full Ranking}\leavevmode\par
\begingroup
\centering
\captionsetup{hypcap=false}\captionof{table}{Cold start with prior-predictive qualities. Full ranking at 10000 new comparisons.}
\label{tab:complete-cold-prior-full_ranking}
\footnotesize
\setlength{\tabcolsep}{3pt}
\begin{tabular}{@{}lcccc@{}}
\toprule
Policy & Avg. risk $\downarrow$ & Credibility (\%) $\uparrow$ & Recovery (\%) $\uparrow$ & Avg. query time (ms) $\downarrow$ \\
\midrule
SPR ($c=10$) & $0.0209\;[0.0204,0.0214]$ & $66.4\;[65.1,67.6]$ & $66.0\;[63.0,68.9]$ & 0.126\\
SPR ($c=20$) & $\mathbf{0.0198}\;[0.0194,0.0203]$ & $70.6\;[69.3,71.8]$ & $71.1\;[68.2,73.8]$ & 0.125\\
SPR ($c=30$) & $0.0203\;[0.0198,0.0208]$ & $\mathbf{71.8}\;[70.5,73.1]$ & $71.1\;[68.2,73.8]$ & 0.128\\
SPR ($c=40$) & $0.0212\;[0.0207,0.0217]$ & $70.7\;[69.3,72.0]$ & $\mathbf{73.5}\;[70.7,76.1]$ & 0.122\\
\midrule
Uniform & $0.0296\;[0.0289,0.0302]$ & $50.5\;[49.0,51.9]$ & $50.4\;[47.3,53.5]$ & 0.0204\\
AR & $0.0291\;[0.0285,0.0298]$ & $51.9\;[50.5,53.4]$ & $52.5\;[49.4,55.6]$ & 0.031\\
AKG & $0.1006\;[0.0993,0.1020]$ & $4.5\;[4.2,4.9]$ & $4.2\;[3.1,5.6]$ & 7.56\\
Quicksort & $0.0292\;[0.0285,0.0299]$ & $51.1\;[49.7,52.5]$ & $51.1\;[48.0,54.2]$ & 0.0112\\
Bayes-Entropy & $0.0267\;[0.0260,0.0274]$ & $54.6\;[53.2,56.0]$ & $53.0\;[49.9,56.1]$ & 0.748\\
D-optimal & $0.0267\;[0.0260,0.0274]$ & $54.5\;[53.1,56.0]$ & $54.6\;[51.5,57.7]$ & 0.769\\
\bottomrule
\end{tabular}
\par
\endgroup
\end{minipage}
\par\medskip

\noindent\begin{minipage}{\linewidth}
\subsection{Warm Start with Prior-Predictive Qualities}
\label{app:warm-prior}

\subsubsection{Top-3 Identification}\leavevmode\par
\begingroup
\centering
\captionsetup{hypcap=false}\captionof{table}{Warm start with prior-predictive qualities. Top-3 identification at 1000 new comparisons.}
\label{tab:complete-warm-prior-top3_selection}
\footnotesize
\setlength{\tabcolsep}{3pt}
\begin{tabular}{@{}lcccc@{}}
\toprule
Policy & Avg. risk $\downarrow$ & Credibility (\%) $\uparrow$ & Recovery (\%) $\uparrow$ & Avg. query time (ms) $\downarrow$ \\
\midrule
SPR ($c=10$) & $0.0409\;[0.0388,0.0429]$ & $85.8\;[84.8,86.8]$ & $84.7\;[82.3,86.8]$ & 0.118\\
SPR ($c=20$) & $0.0347\;[0.0328,0.0366]$ & $88.4\;[87.5,89.3]$ & $88.1\;[85.9,90.0]$ & 0.115\\
SPR ($c=30$) & $0.0335\;[0.0316,0.0355]$ & $88.6\;[87.6,89.6]$ & $88.4\;[86.3,90.2]$ & 0.117\\
SPR ($c=40$) & $\mathbf{0.0327}\;[0.0308,0.0347]$ & $\mathbf{89.0}\;[88.0,90.0]$ & $\mathbf{88.8}\;[86.7,90.6]$ & 0.115\\
\midrule
Uniform & $0.0524\;[0.0500,0.0547]$ & $79.4\;[78.2,80.6]$ & $78.8\;[76.2,81.2]$ & 0.0178\\
AR & $0.0505\;[0.0481,0.0529]$ & $81.0\;[79.8,82.2]$ & $80.6\;[78.0,82.9]$ & 0.0302\\
Hamming-LUCB & $0.0436\;[0.0414,0.0459]$ & $84.2\;[83.0,85.4]$ & $83.9\;[81.5,86.0]$ & 0.0448\\
Top-$k$-aware & $0.0372\;[0.0349,0.0394]$ & $86.3\;[85.2,87.4]$ & $86.7\;[84.5,88.7]$ & 0.274\\
TOP & $0.0493\;[0.0470,0.0517]$ & $81.5\;[80.3,82.7]$ & $79.8\;[77.2,82.2]$ & 0.0173\\
\bottomrule
\end{tabular}
\par
\endgroup
\end{minipage}
\par\medskip

\noindent\begin{minipage}{\linewidth}
\subsubsection{Ranking within Top-3}\leavevmode\par
\begingroup
\centering
\captionsetup{hypcap=false}\captionof{table}{Warm start with prior-predictive qualities. Ranking within top-3 at 1000 new comparisons.}
\label{tab:complete-warm-prior-ordered_top3}
\footnotesize
\setlength{\tabcolsep}{3pt}
\begin{tabular}{@{}lcccc@{}}
\toprule
Policy & Avg. risk $\downarrow$ & Credibility (\%) $\uparrow$ & Recovery (\%) $\uparrow$ & Avg. query time (ms) $\downarrow$ \\
\midrule
SPR ($c=10$) & $0.0374\;[0.0357,0.0391]$ & $72.0\;[70.8,73.2]$ & $69.9\;[67.0,72.7]$ & 0.168\\
SPR ($c=20$) & $0.0335\;[0.0319,0.0350]$ & $76.4\;[75.3,77.5]$ & $75.5\;[72.7,78.1]$ & 0.171\\
SPR ($c=30$) & $0.0317\;[0.0302,0.0333]$ & $77.7\;[76.5,78.9]$ & $77.0\;[74.3,79.5]$ & 0.174\\
SPR ($c=40$) & $\mathbf{0.0313}\;[0.0298,0.0328]$ & $\mathbf{78.2}\;[77.1,79.4]$ & $\mathbf{77.7}\;[75.0,80.2]$ & 0.176\\
\midrule
Uniform & $0.0494\;[0.0474,0.0514]$ & $60.0\;[58.6,61.3]$ & $58.6\;[55.5,61.6]$ & 0.0278\\
AR & $0.0473\;[0.0453,0.0493]$ & $64.1\;[62.7,65.5]$ & $62.5\;[59.5,65.4]$ & 0.0422\\
TOP & $0.0464\;[0.0444,0.0483]$ & $63.6\;[62.1,65.0]$ & $60.5\;[57.4,63.5]$ & 0.0226\\
\bottomrule
\end{tabular}
\par
\endgroup
\end{minipage}
\par\medskip

\noindent\begin{minipage}{\linewidth}
\subsubsection{Full Ranking}\leavevmode\par
\begingroup
\centering
\captionsetup{hypcap=false}\captionof{table}{Warm start with prior-predictive qualities. Full ranking at 10000 new comparisons.}
\label{tab:complete-warm-prior-full_ranking}
\footnotesize
\setlength{\tabcolsep}{3pt}
\begin{tabular}{@{}lcccc@{}}
\toprule
Policy & Avg. risk $\downarrow$ & Credibility (\%) $\uparrow$ & Recovery (\%) $\uparrow$ & Avg. query time (ms) $\downarrow$ \\
\midrule
SPR ($c=10$) & $0.0170\;[0.0165,0.0175]$ & $66.5\;[65.2,67.7]$ & $69.8\;[66.9,72.6]$ & 0.124\\
SPR ($c=20$) & $\mathbf{0.0155}\;[0.0150,0.0160]$ & $71.6\;[70.4,72.8]$ & $71.8\;[68.9,74.5]$ & 0.131\\
SPR ($c=30$) & $0.0155\;[0.0150,0.0160]$ & $\mathbf{72.5}\;[71.2,73.8]$ & $\mathbf{73.6}\;[70.8,76.2]$ & 0.13\\
SPR ($c=40$) & $0.0160\;[0.0155,0.0165]$ & $71.7\;[70.4,73.0]$ & $73.1\;[70.3,75.8]$ & 0.129\\
\midrule
Uniform & $0.0246\;[0.0240,0.0253]$ & $51.0\;[49.6,52.4]$ & $51.4\;[48.3,54.5]$ & 0.0191\\
AR & $0.0240\;[0.0234,0.0247]$ & $52.5\;[51.1,53.9]$ & $52.7\;[49.6,55.8]$ & 0.0365\\
AKG & $0.0576\;[0.0564,0.0588]$ & $8.8\;[8.4,9.2]$ & $8.9\;[7.3,10.8]$ & 12.2\\
Quicksort & $0.0243\;[0.0236,0.0250]$ & $52.0\;[50.6,53.4]$ & $51.0\;[47.9,54.1]$ & 0.0138\\
Bayes-Entropy & $0.0225\;[0.0218,0.0232]$ & $55.3\;[53.8,56.7]$ & $57.5\;[54.4,60.5]$ & 0.997\\
D-optimal & $0.0225\;[0.0219,0.0232]$ & $53.9\;[52.5,55.3]$ & $55.9\;[52.8,58.9]$ & 1.08\\
\bottomrule
\end{tabular}
\par
\endgroup
\end{minipage}
\par\medskip

\noindent\begin{minipage}{\linewidth}
\subsection{Cold Start with Fixed-Grid Qualities}
\label{app:cold-grid}

\subsubsection{Top-3 Identification}\leavevmode\par
\begingroup
\centering
\captionsetup{hypcap=false}\captionof{table}{Cold start with fixed-grid qualities. Top-3 identification at 1000 new comparisons.}
\label{tab:complete-cold-grid-top3_selection}
\footnotesize
\setlength{\tabcolsep}{3pt}
\begin{tabular}{@{}lcccc@{}}
\toprule
Policy & Avg. risk $\downarrow$ & Credibility (\%) $\uparrow$ & Recovery (\%) $\uparrow$ & Avg. query time (ms) $\downarrow$ \\
\midrule
SPR ($c=10$) & $0.0488\;[0.0477,0.0498]$ & $93.0\;[92.5,93.6]$ & $99.2\;[98.4,99.6]$ & 0.0925\\
SPR ($c=20$) & $0.0406\;[0.0398,0.0415]$ & $95.8\;[95.4,96.1]$ & $99.5\;[98.8,99.8]$ & 0.0916\\
SPR ($c=30$) & $0.0387\;[0.0379,0.0396]$ & $96.9\;[96.6,97.1]$ & $\mathbf{99.9}\;[99.4,100.0]$ & 0.0915\\
SPR ($c=40$) & $\mathbf{0.0381}\;[0.0372,0.0390]$ & $\mathbf{97.5}\;[97.3,97.8]$ & $99.8\;[99.3,99.9]$ & 0.0927\\
\midrule
Uniform & $0.0732\;[0.0717,0.0747]$ & $84.3\;[83.4,85.3]$ & $92.9\;[91.1,94.3]$ & 0.0133\\
AR & $0.0693\;[0.0679,0.0706]$ & $87.5\;[86.7,88.4]$ & $94.6\;[93.0,95.8]$ & 0.0251\\
Hamming-LUCB & $0.0561\;[0.0548,0.0574]$ & $92.4\;[91.7,93.1]$ & $97.4\;[96.2,98.2]$ & 0.0411\\
Top-$k$-aware & $0.0439\;[0.0427,0.0451]$ & $94.6\;[94.1,95.2]$ & $98.8\;[97.9,99.3]$ & 0.283\\
TOP & $0.0631\;[0.0616,0.0645]$ & $88.8\;[88.0,89.6]$ & $94.6\;[93.0,95.8]$ & 0.0168\\
\bottomrule
\end{tabular}
\par
\endgroup
\end{minipage}
\par\medskip

\noindent\begin{minipage}{\linewidth}
\subsubsection{Ranking within Top-3}\leavevmode\par
\begingroup
\centering
\captionsetup{hypcap=false}\captionof{table}{Cold start with fixed-grid qualities. Ranking within top-3 at 1000 new comparisons.}
\label{tab:complete-cold-grid-ordered_top3}
\footnotesize
\setlength{\tabcolsep}{3pt}
\begin{tabular}{@{}lcccc@{}}
\toprule
Policy & Avg. risk $\downarrow$ & Credibility (\%) $\uparrow$ & Recovery (\%) $\uparrow$ & Avg. query time (ms) $\downarrow$ \\
\midrule
SPR ($c=10$) & $0.0498\;[0.0489,0.0506]$ & $78.6\;[77.9,79.3]$ & $96.5\;[95.2,97.5]$ & 0.169\\
SPR ($c=20$) & $0.0439\;[0.0432,0.0446]$ & $85.8\;[85.2,86.3]$ & $98.9\;[98.0,99.4]$ & 0.171\\
SPR ($c=30$) & $0.0431\;[0.0424,0.0438]$ & $88.5\;[88.1,89.0]$ & $99.5\;[98.8,99.8]$ & 0.173\\
SPR ($c=40$) & $\mathbf{0.0424}\;[0.0417,0.0432]$ & $\mathbf{90.5}\;[90.0,90.9]$ & $\mathbf{99.7}\;[99.1,99.9]$ & 0.172\\
\midrule
Uniform & $0.0736\;[0.0724,0.0748]$ & $57.9\;[56.9,58.8]$ & $73.8\;[71.0,76.4]$ & 0.0276\\
AR & $0.0695\;[0.0684,0.0706]$ & $64.6\;[63.7,65.5]$ & $83.2\;[80.8,85.4]$ & 0.0387\\
TOP & $0.0630\;[0.0619,0.0641]$ & $69.4\;[68.4,70.3]$ & $84.5\;[82.1,86.6]$ & 0.0225\\
\bottomrule
\end{tabular}
\par
\endgroup
\end{minipage}
\par\medskip

\noindent\begin{minipage}{\linewidth}
\subsubsection{Full Ranking}\leavevmode\par
\begingroup
\centering
\captionsetup{hypcap=false}\captionof{table}{Cold start with fixed-grid qualities. Full ranking at 1000 new comparisons.}
\label{tab:complete-cold-grid-full_ranking}
\footnotesize
\setlength{\tabcolsep}{3pt}
\begin{tabular}{@{}lcccc@{}}
\toprule
Policy & Avg. risk $\downarrow$ & Credibility (\%) $\uparrow$ & Recovery (\%) $\uparrow$ & Avg. query time (ms) $\downarrow$ \\
\midrule
SPR ($c=10$) & $0.0659\;[0.0655,0.0664]$ & $35.5\;[34.8,36.1]$ & $82.3\;[79.8,84.5]$ & 0.113\\
SPR ($c=20$) & $\mathbf{0.0659}\;[0.0654,0.0664]$ & $39.7\;[38.9,40.4]$ & $\mathbf{88.4}\;[86.3,90.2]$ & 0.107\\
SPR ($c=30$) & $0.0663\;[0.0658,0.0668]$ & $40.7\;[39.9,41.4]$ & $88.1\;[85.9,90.0]$ & 0.101\\
SPR ($c=40$) & $0.0665\;[0.0661,0.0670]$ & $\mathbf{42.3}\;[41.5,43.1]$ & $87.3\;[85.1,89.2]$ & 0.0971\\
\midrule
Uniform & $0.0778\;[0.0774,0.0783]$ & $19.4\;[18.9,19.8]$ & $42.9\;[39.9,46.0]$ & 0.014\\
AR & $0.0768\;[0.0763,0.0772]$ & $19.9\;[19.5,20.4]$ & $43.5\;[40.5,46.6]$ & 0.023\\
AKG & $0.1277\;[0.1268,0.1286]$ & $1.2\;[1.2,1.3]$ & $1.0\;[0.5,1.8]$ & 6.43\\
Quicksort & $0.0758\;[0.0753,0.0763]$ & $20.7\;[20.2,21.2]$ & $47.7\;[44.6,50.8]$ & 0.00928\\
Bayes-Entropy & $0.0685\;[0.0680,0.0690]$ & $27.6\;[27.0,28.2]$ & $57.3\;[54.2,60.3]$ & 0.642\\
D-optimal & $0.0700\;[0.0695,0.0704]$ & $27.2\;[26.6,27.9]$ & $56.9\;[53.8,59.9]$ & 0.63\\
\bottomrule
\end{tabular}
\par
\endgroup
\end{minipage}
\par\medskip

\noindent\begin{minipage}{\linewidth}
\subsection{Warm Start with Fixed-Grid Qualities}
\label{app:warm-grid}

\subsubsection{Top-3 Identification}\leavevmode\par
\begingroup
\centering
\captionsetup{hypcap=false}\captionof{table}{Warm start with fixed-grid qualities. Top-3 identification at 1000 new comparisons.}
\label{tab:complete-warm-grid-top3_selection}
\footnotesize
\setlength{\tabcolsep}{3pt}
\begin{tabular}{@{}lcccc@{}}
\toprule
Policy & Avg. risk $\downarrow$ & Credibility (\%) $\uparrow$ & Recovery (\%) $\uparrow$ & Avg. query time (ms) $\downarrow$ \\
\midrule
SPR ($c=10$) & $0.0229\;[0.0218,0.0239]$ & $94.9\;[94.4,95.3]$ & $99.6\;[99.0,99.8]$ & 0.0934\\
SPR ($c=20$) & $0.0171\;[0.0163,0.0179]$ & $96.8\;[96.5,97.1]$ & $99.9\;[99.4,100.0]$ & 0.0933\\
SPR ($c=30$) & $0.0141\;[0.0134,0.0147]$ & $97.8\;[97.6,98.0]$ & $\mathbf{100.0}\;[99.6,100.0]$ & 0.0921\\
SPR ($c=40$) & $\mathbf{0.0131}\;[0.0125,0.0137]$ & $\mathbf{98.2}\;[98.0,98.3]$ & $\mathbf{100.0}\;[99.6,100.0]$ & 0.0937\\
\midrule
Uniform & $0.0349\;[0.0333,0.0365]$ & $89.5\;[88.7,90.3]$ & $96.3\;[94.9,97.3]$ & 0.0134\\
AR & $0.0289\;[0.0274,0.0303]$ & $93.0\;[92.3,93.7]$ & $97.1\;[95.9,98.0]$ & 0.0286\\
Hamming-LUCB & $0.0218\;[0.0206,0.0230]$ & $96.3\;[95.8,96.8]$ & $99.4\;[98.7,99.7]$ & 0.0414\\
Top-$k$-aware & $0.0141\;[0.0131,0.0150]$ & $97.8\;[97.4,98.1]$ & $99.7\;[99.1,99.9]$ & 0.271\\
TOP & $0.0300\;[0.0285,0.0314]$ & $92.0\;[91.3,92.7]$ & $97.5\;[96.3,98.3]$ & 0.0176\\
\bottomrule
\end{tabular}
\par
\endgroup
\end{minipage}
\par\medskip

\noindent\begin{minipage}{\linewidth}
\subsubsection{Ranking within Top-3}\leavevmode\par
\begingroup
\centering
\captionsetup{hypcap=false}\captionof{table}{Warm start with fixed-grid qualities. Ranking within top-3 at 1000 new comparisons.}
\label{tab:complete-warm-grid-ordered_top3}
\footnotesize
\setlength{\tabcolsep}{3pt}
\begin{tabular}{@{}lcccc@{}}
\toprule
Policy & Avg. risk $\downarrow$ & Credibility (\%) $\uparrow$ & Recovery (\%) $\uparrow$ & Avg. query time (ms) $\downarrow$ \\
\midrule
SPR ($c=10$) & $0.0244\;[0.0235,0.0252]$ & $83.1\;[82.5,83.7]$ & $98.3\;[97.3,98.9]$ & 0.167\\
SPR ($c=20$) & $0.0192\;[0.0186,0.0198]$ & $89.3\;[89.0,89.7]$ & $99.8\;[99.3,99.9]$ & 0.17\\
SPR ($c=30$) & $0.0171\;[0.0165,0.0177]$ & $91.7\;[91.4,92.0]$ & $\mathbf{99.9}\;[99.4,100.0]$ & 0.17\\
SPR ($c=40$) & $\mathbf{0.0162}\;[0.0156,0.0167]$ & $\mathbf{93.1}\;[92.7,93.4]$ & $99.8\;[99.3,99.9]$ & 0.171\\
\midrule
Uniform & $0.0355\;[0.0342,0.0367]$ & $67.8\;[66.9,68.8]$ & $84.3\;[81.9,86.4]$ & 0.0275\\
AR & $0.0301\;[0.0289,0.0312]$ & $77.2\;[76.3,78.1]$ & $91.7\;[89.8,93.3]$ & 0.0411\\
TOP & $0.0301\;[0.0290,0.0312]$ & $76.4\;[75.5,77.3]$ & $91.5\;[89.6,93.1]$ & 0.022\\
\bottomrule
\end{tabular}
\par
\endgroup
\end{minipage}
\par\medskip

\noindent\begin{minipage}{\linewidth}
\subsubsection{Full Ranking}\leavevmode\par
\begingroup
\centering
\captionsetup{hypcap=false}\captionof{table}{Warm start with fixed-grid qualities. Full ranking at 1000 new comparisons.}
\label{tab:complete-warm-grid-full_ranking}
\footnotesize
\setlength{\tabcolsep}{3pt}
\begin{tabular}{@{}lcccc@{}}
\toprule
Policy & Avg. risk $\downarrow$ & Credibility (\%) $\uparrow$ & Recovery (\%) $\uparrow$ & Avg. query time (ms) $\downarrow$ \\
\midrule
SPR ($c=10$) & $0.0288\;[0.0285,0.0291]$ & $49.8\;[49.1,50.4]$ & $92.7\;[90.9,94.2]$ & 0.128\\
SPR ($c=20$) & $0.0269\;[0.0266,0.0273]$ & $55.9\;[55.2,56.6]$ & $95.6\;[94.1,96.7]$ & 0.106\\
SPR ($c=30$) & $0.0266\;[0.0263,0.0270]$ & $57.8\;[57.1,58.5]$ & $\mathbf{97.0}\;[95.7,97.9]$ & 0.105\\
SPR ($c=40$) & $\mathbf{0.0266}\;[0.0262,0.0269]$ & $\mathbf{59.0}\;[58.2,59.7]$ & $96.4\;[95.1,97.4]$ & 0.102\\
\midrule
Uniform & $0.0361\;[0.0357,0.0364]$ & $31.8\;[31.2,32.5]$ & $63.7\;[60.7,66.6]$ & 0.0172\\
AR & $0.0357\;[0.0353,0.0361]$ & $32.4\;[31.7,33.1]$ & $63.1\;[60.1,66.0]$ & 0.0247\\
AKG & $0.0484\;[0.0479,0.0490]$ & $10.6\;[10.3,10.9]$ & $21.9\;[19.4,24.6]$ & 7.18\\
Quicksort & $0.0354\;[0.0351,0.0358]$ & $33.1\;[32.4,33.8]$ & $66.4\;[63.4,69.3]$ & 0.0102\\
Bayes-Entropy & $0.0315\;[0.0311,0.0318]$ & $41.7\;[40.9,42.5]$ & $76.0\;[73.3,78.5]$ & 0.663\\
D-optimal & $0.0315\;[0.0311,0.0319]$ & $41.7\;[40.9,42.6]$ & $77.3\;[74.6,79.8]$ & 0.661\\
\bottomrule
\end{tabular}
\par
\endgroup
\end{minipage}
\par\medskip

\noindent\begin{minipage}{\linewidth}
\section{Additional Real-Data Results}\label{app:real-arena}

To match the simulations, we select a ten-model panel from Chatbot Arena human-preference data~\citep{Chiang2024,ArenaData2025}, where each pair of models has at least 100 recorded preference labels excluding ties and ``both bad'' votes. Table~\ref{tab:arena10-theta} reports the BTL maximum-likelihood estimates based on all 7,421 comparisons among these models.

\begingroup
\centering
\captionsetup{hypcap=false}\captionof{table}{Reference Bradley--Terry fit on the 10 models (7,421 recorded comparisons), normalized to $\sum_i\hat\theta_i=0$. Head-to-head is the recorded win share against the next-ranked model, with its comparison count in parentheses. The rule marks the top-3 boundary.}
\label{tab:arena10-theta}
\footnotesize
\setlength{\tabcolsep}{2.2pt}
\begin{tabular}{@{}rlrrrrrr@{}}
\toprule
Rank & Model & $\hat\theta$ & s.e. & \shortstack{Gap to\\next} & \shortstack{Head-to-head\\(votes)} & \shortstack{Total\\votes} & \shortstack{Win\\rate}\\
\midrule
1 & \texttt{gemini-2.5-pro} & 0.855 & 0.049 & 0.437 & 0.566 (143) & 1687 & 0.714\\
2 & \texttt{chatgpt-4o-latest-20250326} & 0.418 & 0.049 & 0.173 & 0.578 (185) & 1505 & 0.615\\
3 & \texttt{gemini-2.5-flash} & 0.245 & 0.045 & 0.095 & 0.515 (233) & 1694 & 0.556\\
4 & \texttt{qwen3-235b-a22b-no-thinking} & 0.149 & 0.048 & 0.078 & 0.545 (143) & 1512 & 0.525\\
5 & \texttt{o4-mini-2025-04-16} & 0.071 & 0.052 & 0.094 & 0.549 (142) & 1259 & 0.511\\
6 & \texttt{mistral-medium-2505} & -0.023 & 0.046 & 0.079 & 0.523 (174) & 1662 & 0.468\\
7 & \texttt{gemma-3-27b-it} & -0.102 & 0.049 & 0.247 & 0.562 (128) & 1440 & 0.461\\
8 & \texttt{gemini-2.0-flash-001} & -0.349 & 0.053 & 0.157 & 0.577 (137) & 1238 & 0.427\\
9 & \texttt{o3-mini} & -0.506 & 0.052 & 0.253 & 0.617 (133) & 1363 & 0.357\\
10 & \texttt{claude-3-5-sonnet-20241022} & -0.759 & 0.052 & -- & -- & 1482 & 0.306\\
\bottomrule
\end{tabular}
\par
\endgroup
\end{minipage}
\par\medskip

\section{Proofs}
\label{app:proofs}

\subsection{Bayes Reports under a Gaussian Posterior}
\label{app:gaussian-bayes-report}

\begin{proof}[Proof of Proposition~\ref{prop:gaussian-bayes-report}]
For any distinct $i,j$, the Gaussian posterior gives
\[
p_{ij}:=\Prob(\theta_i>\theta_j\mid\cD_t)
=\Phi\!\left(\frac{\mu_i-\mu_j}{\sqrt{\Sigma_{ii}+\Sigma_{jj}-2\Sigma_{ij}}}\right).
\]
Since $\Sigma\succ0$, the probability of a tie is zero. For a full ranking $A$, write $i\prec_A j$ if $A$ places $i$ ahead of $j$. Each such pair contributes $p_{ji}$ to the expected number of reversals. By~\eqref{eq:kemeny-distance},
\[
\E[d_{\mathbf k}(A,\cS_{\mathbf k}(\boldsymbol{\theta}))\mid\cD_t]
=\frac1{|\mathcal Q|}\sum_{i\prec_A j}p_{ji}
\ge\frac1{|\mathcal Q|}\sum_{(i,j)\in\mathcal Q}\min\{p_{ij},p_{ji}\}.
\]
Since $p_{ij}\ge p_{ji}$ exactly when $\mu_i\ge\mu_j$, sorting the means in decreasing order attains every pairwise minimum simultaneously. Either order is optimal for equal means. Substituting the Gaussian probabilities into the lower bound gives~\eqref{eq:gaussian-ranking-risk}.
\end{proof}

\subsection{SPR Consistency and Limiting Allocation}
\label{app:spr-consistency}

\begin{proof}[Proof of Theorem~\ref{thm:spr-consistency}]
The likelihood is invariant to a common shift of all qualities. We therefore establish concentration on the subspace of centered qualities, which retains every contrast used by the ranking map.

We first prove that persistent exploration leads to posterior concentration. We then derive the consequences for the ranking report and its risk.

\paragraph*{Persistent Exploration}
For $(i,j)\in\mathcal Q$, write
\[
p_{ij}^\star:=\sigma(\theta_i^\star-\theta_j^\star),
\qquad N_{ij}(t):=\sum_{s=1}^t\ind\{(i_s,j_s)=(i,j)\}.
\]
The score bounds $0\le r_{ij,s-1}\le1$ and policy~\eqref{eq:policy} imply
\begin{equation}
\pi_s(i,j)\ge\frac{e^{-c_s}}{|\mathcal Q|}\ge\frac{e^{-\bar c}}{|\mathcal Q|}=:a>0.
\label{eq:spr-exploration-proof}
\end{equation}
Both $\ind\{(i_s,j_s)=(i,j)\}-\pi_s(i,j)$ and $\ind\{(i_s,j_s)=(i,j)\}(Y_s-p_{ij}^\star)$ are bounded martingale differences, with conditional mean zero given $\cD_{s-1}$. The Azuma--Hoeffding inequality~\citep{Azuma1967} and the Borel--Cantelli lemma give
\[
\frac{N_{ij}(t)}t-\frac1t\sum_{s=1}^t\pi_s(i,j)
\xrightarrow{\mathrm{a.s.}}0,
\qquad
\frac1t\sum_{s=1}^t\ind\{(i_s,j_s)=(i,j)\}(Y_s-p_{ij}^\star)
\xrightarrow{\mathrm{a.s.}}0.
\]
Consequently,
\begin{equation}
\liminf_{t\to\infty}\frac{N_{ij}(t)}t\ge a,
\qquad
\widehat p_{ij}(t):=
\frac{\sum_{s=1}^t\ind\{(i_s,j_s)=(i,j)\}Y_s}{N_{ij}(t)}
\xrightarrow{\mathrm{a.s.}}p_{ij}^\star.
\label{eq:spr-counts-proof}
\end{equation}
We use the empirical proportion only once its denominator is positive. Since $\mathcal Q$ is finite, these conclusions hold simultaneously for all pairs on an event of probability one. Fix a sample path in this event for the remainder of the proof.

\paragraph*{Likelihood Separation}
The BTL likelihood depends only on the centered quality vector $x=P\boldsymbol{\theta}$, where
\[
P:=I_M-\frac{\mathbf1\mathbf1^{\mathsf T}}M,
\qquad H:=\{x\in\mathbb R^M:\mathbf1^{\mathsf T}x=0\},
\qquad x^\star:=P\boldsymbol{\theta}^\star.
\]
The initial distribution of $x$ has a strictly positive density $p(x\mid\cD_0)$ with respect to $(M-1)$-dimensional Lebesgue measure on $H$: the Gaussian prior has this property, and every factor in the finite initial likelihood is positive. Once every pair has been observed, the log likelihood of the new observations is
\[
\ell_t(x):=\sum_{(i,j)\in\mathcal Q}N_{ij}(t)
\left[\widehat p_{ij}(t)(x_i-x_j)-\log\{1+e^{x_i-x_j}\}\right].
\]
Given a realized history, the query probabilities are the same functions of that history for every candidate parameter. They therefore cancel from the posterior, giving $p(x\mid\cD_t)\propto e^{\ell_t(x)}p(x\mid\cD_0)$.

Two consequences of persistent exploration separate the likelihood at the truth from the likelihood at distant alternatives. Very large contrasts predict nearly deterministic outcomes, whereas the empirical frequencies of both outcomes are eventually bounded away from zero for every pair. Among bounded alternatives, any change in the centered vector changes at least one pairwise probability, and that pair receives a positive fraction of the comparisons.

For each $\varepsilon>0$, we show that some deterministic $\kappa_\varepsilon>0$ satisfies, for all sufficiently large $t$,
\begin{equation}
\sup_{\substack{x\in H\\\|x-x^\star\|\ge\varepsilon}}
\frac{\ell_t(x)-\ell_t(x^\star)}t\le-\kappa_\varepsilon.
\label{eq:spr-likelihood-separation}
\end{equation}
Here $\|\cdot\|$ is the Euclidean norm. Define
\[
\eta:=\frac12\min_{(i,j)\in\mathcal Q}\{p_{ij}^\star,1-p_{ij}^\star\}>0.
\]
By~\eqref{eq:spr-counts-proof}, eventually $N_{ij}(t)/t\ge a/2$ and $\widehat p_{ij}(t)\in[\eta,1-\eta]$ for every pair. For $v\in[\eta,1-\eta]$ and $d\in\mathbb R$,
\[
vd-\log(1+e^d)\le-\eta|d|.
\]
For $x\in H$, the largest contrast satisfies $\max_{(i,j)\in\mathcal Q}|x_i-x_j|\ge\|x\|/\sqrt M$. Since every log-likelihood term is nonpositive,
\[
\frac{\ell_t(x)}t\le-\frac{a\eta}{2\sqrt M}\|x\|,
\qquad
\frac{\ell_t(x^\star)}t\ge-B_\star,
\]
where $B_\star:=\max_{(i,j)\in\mathcal Q}\{-\log p_{ij}^\star,-\log(1-p_{ij}^\star)\}<\infty$. Choose $\Lambda>\max\{\|x^\star\|+\varepsilon,\,2\sqrt M(B_\star+1)/(a\eta)\}$. Then $\{\ell_t(x)-\ell_t(x^\star)\}/t\le-1$ whenever $\|x\|>\Lambda$.

On the compact set
\[
K_\varepsilon:=\{x\in H:\|x\|\le\Lambda,\ \|x-x^\star\|\ge\varepsilon\},
\]
the identity
\begin{align}
\frac{\ell_t(x)-\ell_t(x^\star)}t
&=-\sum_{(i,j)\in\mathcal Q}\frac{N_{ij}(t)}t
\operatorname{kl}\!\left(p_{ij}^\star,\sigma(x_i-x_j)\right)\notag\\
&\quad+\sum_{(i,j)\in\mathcal Q}\frac{N_{ij}(t)}t
(\widehat p_{ij}(t)-p_{ij}^\star)
\{(x_i-x_j)-(x_i^\star-x_j^\star)\}
\label{eq:spr-kl-proof}
\end{align}
holds, with $\operatorname{kl}(u,v):=u\log(u/v)+(1-u)\log\{(1-u)/(1-v)\}$. The absolute value of the second sum is uniformly bounded on $K_\varepsilon$ by
\[
2\sqrt2\Lambda\max_{(i,j)\in\mathcal Q}|\widehat p_{ij}(t)-p_{ij}^\star|
\longrightarrow0.
\]
The first sum is bounded above by
\[
-\frac a2\sum_{(i,j)\in\mathcal Q}\operatorname{kl}\!\left(p_{ij}^\star,\sigma(x_i-x_j)\right).
\]
The KL sum is continuous and vanishes on $H$ only at $x^\star$, because equality of all win probabilities determines all pairwise contrasts. Consequently,
\[
\kappa_\varepsilon:=\min\left\{1,\frac a4\min_{x\in K_\varepsilon}
\sum_{(i,j)\in\mathcal Q}\operatorname{kl}\!\left(p_{ij}^\star,\sigma(x_i-x_j)\right)\right\}>0
\]
gives~\eqref{eq:spr-likelihood-separation} for all sufficiently large $t$.

\paragraph*{Posterior Concentration}
The likelihood gap bounds the posterior numerator away from the truth. To control the normalizing integral, it suffices to find a neighborhood with positive initial probability on which the log likelihood falls by at most half that gap.

The gradient of the log likelihood of one observation has norm at most $\sqrt2$. Therefore $\ell_t(x)-\ell_t(x^\star)\ge-\sqrt2\,t\rho$ whenever $\|x-x^\star\|<\rho$. Choose $\rho:=\kappa_\varepsilon/(2\sqrt2)$. Bounding the posterior numerator outside the $\varepsilon$-ball by~\eqref{eq:spr-likelihood-separation}, and its normalizer from below using the $\rho$-ball, gives
\begin{equation}
\Prob_{\boldsymbol{\theta}\sim p(\cdot\mid\cD_t)}
\{\|P\boldsymbol{\theta}-x^\star\|\ge\varepsilon\}
\le
\frac{\exp(-\kappa_\varepsilon t/2)}
{\Prob_{\boldsymbol{\theta}\sim p(\cdot\mid\cD_0)}
\{\|P\boldsymbol{\theta}-x^\star\|<\rho\}}.
\label{eq:spr-posterior-concentration}
\end{equation}
The denominator is strictly positive. For fixed $\cD_0$, the constants are deterministic; only the time after which the bound holds depends on the sample path.

\paragraph*{Report Stabilization and Risk}
Assumption~\ref{ass:spr-cut-point} gives
\[
\Delta:=\min_{1\le\ell<L}(\theta^\star_{(k_\ell)}-\theta^\star_{(k_\ell+1)})>0.
\]
Centering preserves all pairwise differences. If $\|P\boldsymbol{\theta}-x^\star\|<\Delta/4$, each centered coordinate changes by less than $\Delta/4$, so every cross-group gap remains larger than $\Delta/2$. Hence $\cS_{\mathbf k}(\boldsymbol{\theta})=\cS^\star$. Put
\[
w_t:=\Prob_{\boldsymbol{\theta}\sim p(\cdot\mid\cD_t)}
\{\cS_{\mathbf k}(\boldsymbol{\theta})=\cS^\star\}.
\]
Equation~\eqref{eq:spr-posterior-concentration} implies
\[
1-w_t\le
\Prob_{\boldsymbol{\theta}\sim p(\cdot\mid\cD_t)}
\{\|P\boldsymbol{\theta}-x^\star\|\ge\Delta/4\}
\longrightarrow0.
\]
On the event that the latent partition equals $\cS^\star$, a competing report $A$ incurs an extra distance of exactly $d_{\mathbf k}(A,\cS^\star)$. On the complementary event, the triangle inequality limits its possible advantage to the same amount. Weighting these contributions by $w_t$ and $1-w_t$ gives the coefficient $2w_t-1$ below.

For any $A\in\mathcal A_{\mathbf k}$ with $A\ne\cS^\star$, we have
\[
\E_{\boldsymbol{\theta}\sim p(\cdot\mid\cD_t)}
\left[d_{\mathbf k}(A,\cS_{\mathbf k}(\boldsymbol{\theta}))
-d_{\mathbf k}(\cS^\star,\cS_{\mathbf k}(\boldsymbol{\theta}))\right]
\ge(2w_t-1)d_{\mathbf k}(A,\cS^\star).
\]
Almost surely, $w_t>1/2$ for every sufficiently large $t$. Then the right-hand side is strictly positive for every $A\ne\cS^\star$, so the Bayes report equals $\cS^\star$ from some almost surely finite time onward. Finally, Bayes optimality and $0\le d_{\mathbf k}\le1$ imply
\[
0\le R_t\le\E[d_{\mathbf k}(\cS^\star,\cS_{\mathbf k}(\boldsymbol{\theta}))\mid\cD_t]\le1-w_t\longrightarrow0.
\]
These statements establish all three conclusions in~\eqref{eq:spr-consistency}.
\end{proof}

\paragraph*{Consequence for the Sampling Allocation}
For every $(i,j)\in\mathcal Q$, the risk decomposition gives
\[
0\le r_{ij,t}\le\sum_{(u,v)\in\mathcal Q}r_{uv,t}=|\mathcal Q|R_t\xrightarrow{\mathrm{a.s.}}0.
\]
Since $0\le c_{t+1}\le\bar c$, all logits $c_{t+1}r_{ij,t}$ converge almost surely to zero. Continuity of the softmax map yields
\[
\pi_{t+1}(i,j)
=\frac{e^{c_{t+1}r_{ij,t}}}{\sum_{(u,v)\in\mathcal Q}e^{c_{t+1}r_{uv,t}}}
\xrightarrow{\mathrm{a.s.}}\frac1{|\mathcal Q|}.
\]
Combining the Ces\`aro limit of these probabilities with the martingale count limit above proves $N_{ij}(t)/t\to1/|\mathcal Q|$ almost surely, as stated in Remark~\ref{rem:spr-uniform}.

\subsection{Budget Certificate}
\label{app:planning-proof}

\begin{proof}[Proof of Theorem~\ref{thm:planning}]
Condition throughout on $\cD_t$. Since $(K+1)\eta\ge1$, we have $1\le r\le K$. All simulated stopping times are almost surely finite, so the selected budget is finite.

\emph{(i)} Attach independent uniform $(0,1)$ variables to the $K+1$ stopping times, independently of the continuations, and use them to break ties.
By exchangeability, the rank $R$ of the future stopping time is uniform on $\{1,\ldots,K+1\}$.
On $\{R\le r\}$ at most $r-1$ calibration times are strictly smaller than $T_\pi$. Consequently,
\[
\Prob(T_\pi\le T_{(r)}\mid\cD_t)\ge\Prob(R\le r\mid\cD_t)=\frac{r}{K+1}\ge 1-\eta.
\]

\emph{(ii)} Let $A$ be the event that the report at stopping lies within Kemeny distance $\epsilon$ of the true partition. For each $s\ge0$, $\{T_\pi=s\}$ is determined by $\cD_{t+s}$. Conditional on $\cD_t$, the calibration budget is independent of the future quality draw and the entire future path. Thus, on $\{T_\pi=s\}$, exact posterior inference gives
\[
\Prob(A\mid\cD_{t+s},\widehat n_{\mathrm{cert}})=\Gamma_{t+s,\epsilon}\ge1-\delta.
\]
Summing over the possible stopping times and averaging over the budget gives
\begin{align*}
\Prob(T_\pi\le\widehat n_{\mathrm{cert}},A\mid\cD_t)
&=\sum_{s=0}^{\infty}\E\!\left[\ind\{T_\pi=s\le\widehat n_{\mathrm{cert}}\}\Gamma_{t+s,\epsilon}\mid\cD_t\right]\\
&\ge(1-\delta)\Prob(T_\pi\le\widehat n_{\mathrm{cert}}\mid\cD_t)\\
&\ge(1-\delta)\frac{r}{K+1}\ge(1-\delta)(1-\eta),
\end{align*}
where the second inequality follows from the rank bound in part~\emph{(i)}.
\end{proof}

\end{document}